\documentclass{article}

\usepackage{arxiv}

\usepackage[utf8]{inputenc} 
\usepackage[T1]{fontenc}    
\usepackage{hyperref}       
\usepackage{url}            
\usepackage{booktabs}       
\usepackage{amsfonts}       
\usepackage{nicefrac}       
\usepackage{microtype}      
\usepackage{graphicx}
\usepackage{natbib}
\usepackage{doi}
\usepackage{amsmath}
\usepackage{siunitx}
\usepackage{mathtools}
\usepackage{ulem}
\usepackage{amsthm}
\usepackage{amssymb}
\usepackage{float}
\usepackage{svg}

\usepackage{lineno}
\AtBeginDocument{\raggedbottom}
\theoremstyle{definition}

\theoremstyle{plain} %
\newtheorem{model}{Model}[section]

\newcommand{\widebreve}[1]{%
  \leavevmode\vbox{\offinterlineskip
    \ialign{##\cr
      \hidewidth\scalebox{1.5}[0.5]{\raisebox{-0.05ex}{$\smallsmile$}}\hidewidth\cr
      \noalign{\kern-0.45ex}
      $#1$\cr
    }%
  }%
}
\usepackage{variable_macros}

\title{Hogwild Hartigan $k$-means Clustering}

\author{
Adar~Pfeffer\\
	Department of Applied Mathematics\\
	Brandeis University\\
	Waltham, MA, 02453 \\
    \And
   David~Silva-Sánchez\\   Department of Applied and Computational Mathematics \\
   Yale University \\
   New Haven, CT, 06511 \\
   	\And
    Ziling~Chen\\
	Department of Statistics and Data Science\\
	Yale University\\
	New Haven, CT, 06511 \\
    \And
    Roy~R.~Lederman\thanks{Corresponding author: roy.lederman@yale.edu}\\
    Department of Statistics and Data Science\\
    Yale University\\
    New Haven, CT, 06511\\
    }

\date{\today}

\begin{document}
\maketitle

\begin{abstract}
Clustering is a fundamental operation in statistics and data science. It has recently been shown that in high-dimensional, high-noise regimes, Lloyd's widely used algorithm cannot improve on its initial partition with high probability. Hartigan's algorithm is a greedy alternative that does not suffer from the same pathology but, unlike Lloyd's algorithm, has to iterate sample-by-sample. To exploit the parallelism of Lloyd-style batch updates, we investigate whether Hartigan’s reassignment criterion can be applied to multiple samples at once.
Such iterations do not inherit the monotonicity of Lloyd's and Hartigan's algorithms; empirically, applying Hartigan's reassignment criterion to all samples at once is prone to several types of failures. 

We propose Hogwild Hartigan, which applies Hartigan's reassignment criterion to mini-batches. In our synthetic experiments, a GPU-parallelized Hogwild Hartigan achieves normalized mutual information comparable to that of a Hartigan's algorithm CPU baseline, with runtime speedups on the order of 100-fold in computationally intensive regimes.

\end{abstract}

\section{Introduction}
One of the best-known formulations of the clustering problem is $k$-means \citep{macqueen1967multivariate}, which aims to find a clustering that minimizes the intra-cluster variance. The most common approach toward approximating solutions to the $k$-means problem is Lloyd's algorithm \citep{lloyd1982least, forgy1965cluster}, an iterative algorithm whose batch operations lend themselves to parallelization; for some initial partition, the algorithm computes the average of each cluster, and then assigns each sample to the cluster whose average is nearest in Euclidean distance. The algorithm alternates between these two steps until convergence. For a more thorough definition of the algorithm, see Section 2.3.1.
\par There has been a recent increase in applications demanding analysis of high-dimensional data, such as protein imaging. It has been observed that Lloyd's algorithm encounters difficulties when working on high-dimensional data \citep{hartigan1975clustering, steinley2006k, zha2001spectral, ding2004k}.
It has been shown \citep{lederman2026catastrophic} that in high-dimensional, high-noise regimes, Lloyd's algorithm experiences a pathological failure which is mitigated by Hartigan's algorithm, which updates one sample at a time based on a different greedy criterion.

\par While Hartigan's algorithm is guaranteed to be monotone only when applied one-sample-at-a-time, it is a natural question to ask if we can apply the Hartigan criterion in a Lloyd-style batch, so that it can avoid stagnation in high dimensions while exploiting modern hardware with parallelization. The obvious approach would be to apply the Hartigan criterion to the entire dataset, and only recompute centroids after all samples have been reassigned; we call this algorithm \textit{Simultaneous Hartigan}. We demonstrate empirically that Simultaneous Hartigan can fail to converge, often yielding empty clusters and infinite periodic cycles. However, motivated by the Simultaneous Hartigan concept, we propose a similar algorithm, which we refer to as \textit{Hogwild Hartigan}, that does Hartigan assignment only on a random subset of the data, selected each iteration anew, without reassigning samples outside of that subset. 
In our experiments, Hogwild Hartigan makes substantial runtime improvements over the online, non-parallelizable version in computationally intense regimes with little loss to clustering quality. We note that neither Simultaneous Hartigan nor Hogwild Hartigan are necessarily monotonic in the $k$-means objective.

\par The name Hogwild Hartigan draws inspiration from the lock-free version of stochastic gradient descent in \cite{recht2011hogwild}, but it does not imply the multi-worker asynchronous structure of the original algorithm (which is an interesting future direction).

\par \textbf{Main Empirical Results.} Over the regimes we surveyed, Simultaneous Hartigan experienced an overall mean failure rate of 52.86\% in high dimension and 31.65\% in low dimension. Nearly every regime we tested with more than two clusters had a failure rate higher than 1\%. In regimes with large and high-dimensional datasets, the mean runtime of GPU-based Hogwild Hartigan was between 83 and 361 times smaller than a modified version of Burkardt's CPU implementation of Online Hartigan in Fortran 77 \citep{hartigan1979algorithm, burkardt2008asa136} (see Figure~\ref{fig:heatmap-runtime}). 
We did not observe a considerable difference in quality metrics between the outputs of our Hogwild Hartigan implementation and the modified Fortran Online Hartigan implementation, which is a higher-precision implementation of Hartigan's original online algorithm. 

\par \textbf{Prior Art.} The $k$-means problem and algorithms relating to it have been extensively studied \citep{steinley2006k, bock2008origins}. Previous comparisons between Lloyd's and Hartigan's algorithms include \citet{telgarsky2010hartigan, lederman2026catastrophic, slonim2013hartigan}. More theoretical discussions of Lloyd's algorithm can be found in \citet{bottou1994convergence}; more theoretical discussions of Hartigan's are in \citet{telgarsky2010hartigan}. Our results complement these lines of work by empirically demonstrating the practical benefits of Hogwild Hartigan in computationally intense regimes.

The work was conducted in the summers of 2025 and 2026. 
In concurrent work, \cite{raff2026batched} propose a different guarded approach. We expect that the approaches have advantages in different regimes, but their paper came after we completed the experiments and is therefore not included.

The current manuscript is a preliminary report of our results.

\section{Preliminaries} \label{sec:preliminaries}
This section collects the definitions and notation used throughout the paper. The index set $\{1, 2, \ldots, n\}$ is denoted by $[n]$. The vector Euclidean norm is denoted by $\| \cdot \|$.

\subsection{The $k$-means Problem}\label{sec:preliminaries:kmeans}

The $k$-means problem seeks to partition $n$ samples $x_1, \ldots, x_n \in \mathbb{R}^d$ into $K$ clusters $S_1, \ldots, S_K$ such that the within-cluster Sum of Squared Errors (SSE) is minimized:
\begin{equation}
    \argmin_P \sum_{k=1}^K \sum_{i \in S_k} \|x_i - \mu(S_k)\|^2,
    \label{eq:kmeans_loss}
\end{equation}

 where $\mu(S_k) = |S_k|^{-1} \sum_{i \in S_k} x_i$ is the arithmetic mean, or \textit{centroid}, of samples whose indices belong to cluster $k$. We denote the assignment of the $i$-th sample $x_i$ by $z_i \in [K]$ and define the $k$-th cluster as the set of sample indices sharing that assignment, $S_k := \{i \in [n] : z_i = k\}$. We define the $k$-th class $S_k^\star$ as the ground-truth cluster $k$: $S_k^\star := \{i \in [n] : z_i^\star = k\}$. The collection $P := \{S_1, \ldots, S_K\}$ is a partition of $[n]$ that represents the state of the clustering. When necessary, we denote the iteration $t$ with a superscript so that, for example, $P^{(t)}$ is the partition at iteration $t$. The $k$-means problem is known to be NP-hard \citep{aloise2009np}.

\subsection{Observational Model}

We consider two Gaussian models that differ in how the ground-truth class sizes are generated. In both models, $\tau^2>0$ is the signal variance and $\sigma^2>0$ is the noise variance. Observations have the form
\begin{equation}
    x_i=\mu_{z_i^\star}^\star+\xi_i,\qquad i\in[n],
    \label{eq:gaussian-observation}
\end{equation}
where $\mu_k^\star$ is the center of ground-truth class $k$ and $\xi_i$ is the noise vector. The class centers and noise vectors satisfy
\begin{equation}
\mu_1^\star,\ldots,\mu_K^\star
\overset{\mathrm{i.i.d.}}{\sim}\mathcal{N}(0,\tau^2 I_d),
\qquad
\xi_1,\ldots,\xi_n
\overset{\mathrm{i.i.d.}}{\sim}\mathcal{N}(0,\sigma^2 I_d).
\end{equation}

The labels are independent of the class centers, and the noise vectors are independent of both centers and labels.

\begin{model}[Equally-Sized Classes]\label{mod:gmm1}
Assume that $K$ divides $n$, and set $b=n/K$. The ground-truth labels are fixed as
\begin{equation}
z_i^\star=\lceil i/b\rceil, i\in[n].
\end{equation}
Thus $|S_k^\star|=b$ for every $k\in[K]$.

\end{model}

\begin{model}[Randomly-Sized Classes]\label{mod:gmm2}
The ground-truth label vector follows the joint distribution of $n$ independent uniform draws from $[K]$, conditioned on every class being nonempty. This distribution can be achieved by redrawing the entire label vector whenever a class is empty. The resulting class-size vector
\begin{equation}
    (|S_1^\star|,\ldots,|S_K^\star|)
\end{equation}
has a $\mathrm{Multinomial}(n;1/K,\ldots,1/K)$ distribution conditioned on every entry being strictly positive.
\end{model}

Under either model, the observations are conditionally independent given the class centers and labels, with
\begin{equation}
    x_i\mid z_i^\star,\mu_1^\star,\ldots,\mu_K^\star
        \sim\mathcal{N}(\mu_{z_i^\star}^\star,\sigma^2 I_d).
\end{equation}

\subsection{Lloyd's Well-Known Algorithm and Hartigan's Lesser-Known Alternative}

We now describe Lloyd's and Hartigan's algorithms for $k$-means, and previous comparisons between them to motivate a new algorithm.

\subsubsection{Lloyd's Algorithm and Stagnation in High Dimensions}
Lloyd's algorithm is an alternating two-step heuristic that converges to a fixed point in the assignment map starting from an initial partition \citep{lloyd1982least}. In the assignment step, each sample is assigned to the cluster whose centroid is nearest in Euclidean distance. In the averaging step, once all samples have been considered, the centroids are recomputed for each cluster. These two steps alternate until no updates to the partition occur. Lloyd's algorithm is monotonically non-increasing in the SSE, and is guaranteed to converge.

\emph{Assignment step.} Given the current centroids $\mu(S_1^{(t)}), \ldots, \mu(S_K^{(t)})$, reassign each sample to the nearest centroid:
\begin{equation}
    z_i^{(t+1)} \in \argmin_{k \in [K]} \|x_i - \mu(S_k^{(t)})\|^2, \qquad i \in [n].
    \label{eq:lloyd-reassignment}
\end{equation}
\emph{Averaging step.} After calculating the new assignments, recompute each centroid:
\begin{equation}
    \mu(S_k^{(t+1)}) = \frac{1}{|S_k^{(t+1)}|} \sum_{i \in S_k^{(t+1)}} x_i, \qquad k \in [K].
    \label{eq:lloyd:averaging}
\end{equation}

Termination does not guarantee recovery of the ground-truth classes. For a two-class isotropic Gaussian model, \citet{lederman2026catastrophic} show nearly all approximately balanced partitions are fixed points of Lloyd's algorithm with high probability under suitable noise and dimensionality conditions. Consequently, an initial partition in this family can remain unchanged even when it poorly reflects the ground truth. This stagnation motivates considering an existing reassignment criterion from the Hartigan algorithm that can improve such partitions.

\subsubsection{Hartigan's Algorithm}
Hartigan's algorithm is a greedy procedure that updates one assignment at a time \citep[pp.~1678--1679]{slonim2013hartigan}. Starting from an initial partition, a given sample $x_i$ is assigned to the cluster whose centroid is nearest according to the Hartigan weighted distance shown below. It can be shown that reassigning a sample in this fashion is equivalent to reassigning the sample to the cluster that yields the largest decrease in SSE (Equation \ref{eq:kmeans_loss}); for a proof, see \citet{telgarsky2010hartigan}. After each reassignment, the affected centroids are recomputed (Equation \ref{eq:lloyd:averaging}). The assignment and averaging steps repeat in alternation until no further reassignments are accepted. Hartigan's algorithm is monotonically non-increasing in the SSE, and is guaranteed to converge.

\emph{Assignment step.} Given the current centroids $\mu(S_1^{(t)}), \ldots, \mu(S_K^{(t)})$ and current assignments $z^{(t)}_1, \ldots, z^{(t)}_n$, reassign $x_i$ to the nearest centroid according to the \textit{Hartigan weighted distance}:
\begin{equation}\label{eq:hartigan:assignment}
\Delta_\mathrm{H}^2(x_i,S_k^{(t)}) \coloneqq
\begin{cases}
\frac{|S_k^{(t)}|}{|S_k^{(t)}|-1}\,\|x_i-\mu(S_k^{(t)})\|^2, & \text{if } i\in S_k^{(t)},\\[3pt]
\frac{|S_k^{(t)}|}{|S_k^{(t)}|+1}\,\|x_i-\mu(S_k^{(t)})\|^2, & \text{if } i\notin S_k^{(t)}.
\end{cases}
\end{equation}
The new assignment for the sample is then $z_i^{(t+1)} \in \argmin_{k \in [K]} \Delta_\mathrm{H}^2(x_i, S_k^{(t)})$. If $|S_k^{(t)}| = 1$ and $i \in S_k^{(t)}$, then $\Delta_\mathrm{H}^2(x_i, S_k^{(t)}) := 0$. We call one consideration of all samples in the dataset an epoch.

While Hartigan's algorithm avoids Lloyd's stagnation, its inherently sequential reassignments make it unfriendly to parallelization.

\section{Simultaneous Hartigan}
In this section we first consider an algorithm which we refer to as \textit{Simultaneous Hartigan}, the natural vectorization of Online Hartigan that we discuss above. We will later empirically demonstrate that Simultaneous Hartigan encounters certain failure modes that make it highly unreliable. In the next section, we consider a similar alternative, which we call \textit{Hogwild Hartigan}, that, in our experiments, avoids the failures of Simultaneous Hartigan while still achieving the runtime goals of parallelization.

\subsection{The Algorithm}
Simultaneous Hartigan is an alternating two-step heuristic that starts from an initial partition. In the assignment step, each sample is assigned to the cluster whose centroid is nearest in Hartigan weighted distance (Equation \ref{eq:hartigan:assignment}). In the averaging step, after \textit{all} samples have been considered, the centroids are recomputed for each cluster (Equation \ref{eq:lloyd:averaging}). These two steps are repeated in alternation until no updates to the partition occur. Simultaneous Hartigan \textit{does not guarantee monotonicity in the SSE or convergence}.

\emph{Assignment step.} Given the current centroids $\mu(S_1^{(t)}), \ldots, \mu(S_K^{(t)})$, reassign each sample to the centroid nearest in Hartigan weighted distance:
\begin{equation}
    z_i^{(t+1)} \in \argmin_{k \in [K]} \Delta_\mathrm{H}^2(x_i,S_k^{(t)}), \qquad i \in [n].
    \label{eq:batch-hartigan:assignment}
\end{equation}

\subsection{Failure Modes of Simultaneous Hartigan}

We have observed that Simultaneous Hartigan falls into two major failure modes: empty clusters and infinite loops. Because of its sequential nature, Online Hartigan clusters can only decrease in size one sample at a time, meaning an empty cluster $|S_k^{(t)}| = 0$ can only occur if $|S_k^{(t-1)}| = 1$. However, since singletons are their own centroids, their Hartigan weighted distance to their own cluster is zero by definition (we exclude the handling of duplicate points for simplicity). This means they can never be reassigned to a different cluster: an empty cluster is impossible. However, Simultaneous Hartigan does simultaneous assignments, not sequential, so it is possible that $|S_k^{(t)}| = 0$ even if $|S_k^{(t-1)}| \geq 2$. Similarly, since Online Hartigan only accepts a reassignment if the SSE decreases, an infinite cycle is impossible; Simultaneous Hartigan cannot make the same guarantee. Both failures lead to undesirable results, with an infinite loop preventing convergence outright.

\section{Hogwild Hartigan}
Despite Simultaneous Hartigan's failures, we remain motivated by the concept. In this section, we describe an alternative algorithm we call Hogwild Hartigan that, empirically, avoids the Simultaneous Hartigan failures while lending itself to parallelization.

\par Instead of the whole dataset, Hogwild Hartigan only executes the two-step heuristic outlined for the vectorized version on a random subset of the data $M^{(t)}$, selected each iteration anew, whose size is dictated by a parameter $p \in (0, 1 - \frac{K}{n}]$ such that $|M^{(t)}| = \lceil pn \rceil$. At the beginning of the assignment step, first randomly select exactly one point from each cluster to be excluded from $M^{(t)}$: $M_{\mathrm{ex}}^{(t)} \subset [n]$ with

\begin{equation}
    |M_{\mathrm{ex}}^{(t)} \cap S_k^{(t)}| = 1, \forall k \in [K].
    \label{eq:minibatch-exclusion}
\end{equation}

Afterwards, take a random subset of the remaining indices $M^{(t)} \subset[n] \setminus M_{\mathrm{ex}}^{(t)}$. From there, compute the reassignments for all samples whose indices belong to $M^{(t)}$, and then recompute all centroids (Equation \ref{eq:lloyd:averaging}). Samples whose indices do not belong to $M^{(t)}$ remain in their current assignment until they are selected. 
\par The algorithm repeats iteratively 
until no reassignments are accepted $q$ times in a row, whereupon a full Simultaneous Hartigan assignment step is executed. The Simultaneous Hartigan step is only a convergence check, and samples are not reassigned even if Simultaneous Hartigan concludes they should be. If Simultaneous Hartigan concludes reassignment is still necessary, then the algorithm proceeds with Hogwild Hartigan until no reassignments are accepted $q$ times in a row once again. Once the Simultaneous Hartigan step no longer proposes any alterations to the partition, the algorithm terminates. Hogwild Hartigan does not guarantee monotonicity in the SSE.

\emph{Assignment step.} Given the current centroids $\mu(S_1^{(t)}), \ldots, \mu(S_K^{(t)})$, reassign each sample in the mini-batch to the centroid nearest in Hartigan weighted distance:
\begin{equation}
    z_i^{(t+1)} \in \argmin_{k \in [K]} \Delta_\mathrm{H}^2(x_i,S_k^{(t)}), \qquad i \in M^{(t)}.
    \label{eq:mini-batch-assignment}
\end{equation}

\subsection{How Hogwild Hartigan Avoids Simultaneous Hartigan's Failures}
Hogwild Hartigan avoids empty clusters by construction (assuming no empty clusters in the initialization): Equation \ref{eq:minibatch-exclusion} ensures that at least one sample per cluster cannot be considered for reassignment at each iteration.

We have observed Hogwild Hartigan getting stuck in long cycles for $p = 1 - K/n$ (the maximum), in both single and double precision. In rare instances, we observed non-terminating cycles at other large $p$ below the maximum when Hogwild Hartigan was run in single precision. It is intuitive that as $p \rightarrow 1$, and Hogwild Hartigan becomes more like Simultaneous Hartigan, cycling behavior becomes more common. All of our numerical experiments that run Hogwild Hartigan do so in double precision, where we empirically no longer observe failure-inducing cycles except at or very near the maximum proportion. For this reason, we do not consider the maximum proportion when reporting our numerical experiments.

\subsection{Implementations}

Various implementations of all algorithms discussed in this paper can be found at \url{https://github.com/AdarPfeffer/hogwild-hartigan-k-means-clustering}, as well as more figures relating to results outlined in Section 5. 

\subsubsection{CPU Implementations}
Our implementations of the Online Hartigan algorithm use local centroid updates every time a particular point $x_j$ is reassigned from $S_k$ to $S_l$, according to:

\begin{equation}
    \mu(S_k^{(t+1)}) = \frac{ |S_k^{(t)}| \cdot  \mu(S_k^{(t)}) - x_j}{|S_k^{(t)}| - 1}
\end{equation}

and

\begin{equation}
    \mu(S_l^{(t+1)}) = \frac{ |S_l^{(t)}| \cdot  \mu(S_l^{(t)}) + x_j}{|S_l^{(t)}| + 1}.
\end{equation}

This strategy reduces the number of operations from $O(dn)$ to $O(d)$ per centroid recomputation. In addition, we employ other strategies that Hartigan and Wong use in their original AS~136, such as not recalculating distances to clusters that have not been updated \citep{hartigan1979algorithm}. Our CPU implementations use Numba, which is a library that compiles Python code into machine code using LLVM compilation \citep{lam2015numba}. Our timing results do not include the initial run of the algorithm where this compilation occurs. As our main CPU runtime benchmark, we use Burkardt's Fortran Online Hartigan, a double-precision implementation of Hartigan and Wong's original AS~136 \citep{burkardt2008asa136}. We added timing instrumentation to Burkardt’s implementation and restored the 1979 algorithm’s rule for using recent changes in cluster membership to decide which candidate clusters to examine. The modified source is in the repository. For the rest of this report, we will refer to this primary benchmark implementation as ``CPU Fortran Online Hartigan,'' and our own implementation in Numba as ``CPU Numba Online Hartigan.'' We will use an unqualified ``Online Hartigan'' to refer to the algorithm itself.  

\subsubsection{GPU Implementations}
Below we describe what our GPU implementation of Hogwild Hartigan computes in each step of an iteration.

\par
\emph{Assignment Step}. Let $m = |M^{(t)}|$, let $B \in \mathbb{R}^{m \times d}$ be the matrix whose rows are the samples in the mini-batch, and let $C \in \mathbb{R}^{K \times d}$ be the matrix of centroids. Using the expansion $\|x_i - \mu(S_k)\|^2 = \|x_i\|^2 + \| \mu(S_k) \|^2 - 2x_i^{\mathsf{T}} \mu(S_k)$ with

\begin{equation}
    u_i=\|B_{i,:}\|^2,
    \qquad
    v_k=\|C_{k,:}\|^2,
\end{equation}

the squared Euclidean distances from every sample in the mini-batch to every centroid are computed together as \begin{equation}
    D
    =u\mathbf{1}_K^\top
     +\mathbf{1}_m v^\top
     -2BC^\top
    \in\mathbb{R}^{m\times K},
\end{equation}
where $\mathbf{1}_r$ denotes the vector of $r$ ones. The Hartigan weighted distances are then applied entrywise.

\emph{Averaging Step}. Let $Z$ be an $n \times K$ matrix with $Z_{ik} = 1$ if $z_i = k$ and $0$ otherwise. If the full $n \times d$ data matrix is $X$, then $Z^\mathsf{T}X$ is a $K \times d$ matrix where the $k$-th row is the sum of all samples in cluster $k$. Simply dividing each row by the cluster size yields the updated set of centroids.

\subsubsection{Precision}
We have observed that Hartigan's original implementation experiences numerical instability when run in single precision. The Online Hartigan algorithm loses its guarantee of monotonicity and can experience infinite, periodic cycling between partitions similar to the behavior outlined in our discussion of Simultaneous Hartigan. In double precision, we no longer observe this behavior empirically. Therefore, instead of the original single-precision implementation, we use the CPU Fortran Online Hartigan implementation discussed earlier. Our implementations of the algorithms discussed thus far all exhibit similar behavior; therefore \textit{all our implementations are run in double precision}.

\section{Numerical Experiments}
In this section we show our empirical results on the failure rates of Simultaneous Hartigan and how they change with certain common parameters. We later discuss GPU runtime and clustering quality for our implementations of Hogwild Hartigan compared with Online Hartigan. We show that our implementation of Hogwild Hartigan runs orders of magnitude faster on GPU compared to Online Hartigan implementations while maintaining good quality results in the regimes tested. 

\subsection{Simultaneous Hartigan Failure Rates}
Here we discuss the failures of Simultaneous Hartigan. Our experiment consisted of a survey of 5320 parameter regimes, formed by sweeping the parameters ($b, K, d, \tau^2/\sigma^2$) across specific values. For each regime, we generate 1000 new datasets using Model \ref{mod:gmm1} and run each of them until convergence, a failure is detected, or the maximum iteration count of 500 is reached. In total, this leads to 5.32 million datasets tested; none reached the maximum iteration count we set. We initialize clusters by taking a random subset of $K$ samples, and then executing a Lloyd assignment (Equation \ref{eq:lloyd-reassignment}) on the entire dataset using those $K$ points as centroids.

\par We detect infinite loops by comparing the hash of the partition array at iteration $t$ with all previous hashes; a duplicate indicates the partition has repeated and is in a loop. While empty clusters can cause infinite loops, we consider the two failure modes mutually exclusive when counting them. That is to say, an empty cluster that causes a cycle will only count as an empty cluster. Below we present results for high-dimensional regimes; data on low-dimensional regimes is provided in Appendix \ref{sec:low-d-batch-hartigan-appendix}. Data beyond what is presented in our figures can be found in our GitHub repository.

\subsubsection{Empty Clusters}
\begin{figure}[H]
    \centering
    \includegraphics[width=1\linewidth]{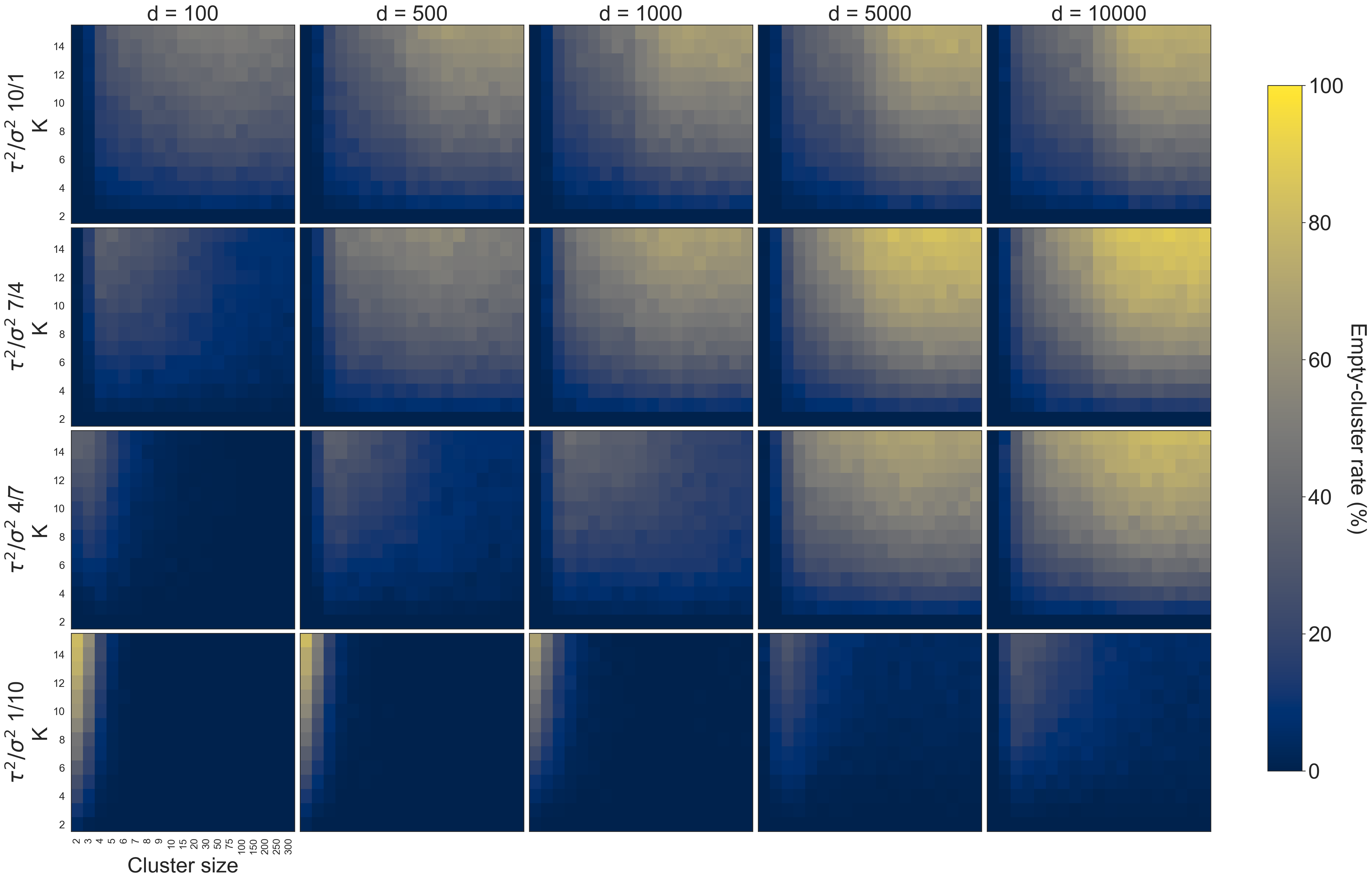}
    \caption{Empty cluster rate across the parameters $(b, K, d, \tau^2/\sigma^2)$, using synthetic data generated with Model \ref{mod:gmm1} and restricting focus to high $d$. Each pixel represents the proportion of datasets out of 1000 that exhibited an empty cluster in the given regime. The empty cluster rate is quite high in many regimes and appears to even increase with cluster size. The rate also appears to increase with dimensionality and the number of clusters.}
    \label{fig:empty-cluster-high-d}
\end{figure}

In Figure \ref{fig:empty-cluster-high-d}, we present Simultaneous Hartigan's empirical empty cluster rate across the regime parameters $(b, K, d, \tau^2/\sigma^2)$, restricting our focus to high dimension. Empty clusters appear to occur mostly in regimes with large clusters and high signal, or very small clusters and high noise. Many of these trends are contrary to what we observe in lower dimensions (Appendix \ref{sec:low-d-batch-hartigan-appendix}).

\subsubsection{Infinite Loops}
Infinite loops, empirically, are periodic and deterministic once begun. The period of infinite loops varies from regime to regime; the most common period is 2, then 4, then 6. 99.9998\% of loops we observed in high dimension have even-numbered periods, although some odd-numbered loops do occur. The largest loop we observed in high dimension cycled through 14 unique partitions; in low dimension, it was 18.
\par
\begin{figure}[H]
    \centering
    \includegraphics[width=1\linewidth]{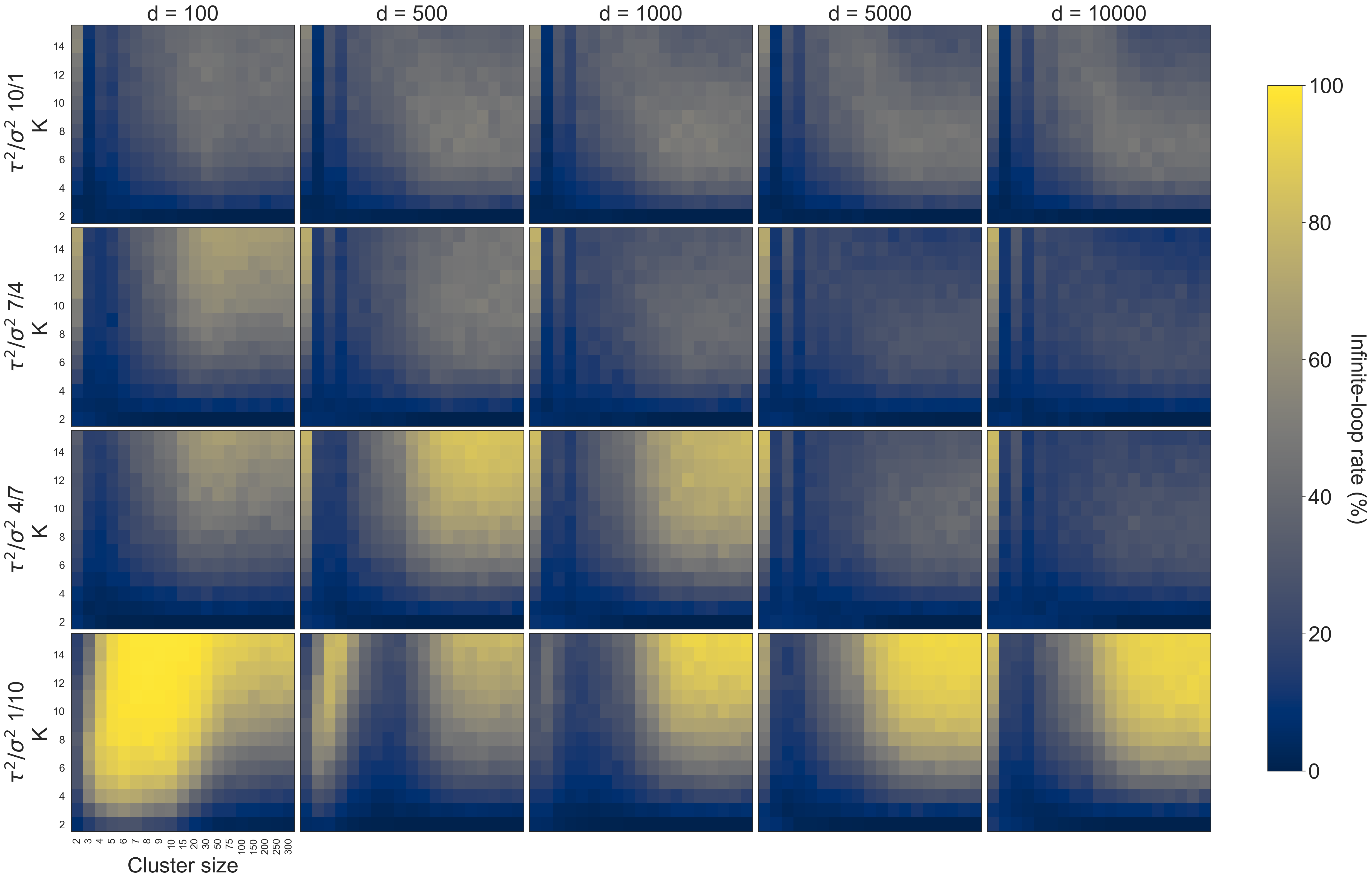}
    \caption{Infinite loop rate for Simultaneous Hartigan across $(b, K, d, \tau^2/\sigma^2)$ with synthetic data generated using Model \ref{mod:gmm1}. Each pixel represents the proportion of datasets out of 1000 that exhibited an infinite loop in the given regime. 
    }
    \label{fig:infinite-loops-high-d}
\end{figure}

 In Figure \ref{fig:infinite-loops-high-d}, we present Simultaneous Hartigan's empirical infinite loop rate across $(b, K, d, \tau^2/\sigma^2)$, restricting our focus to large $d$ again.

\subsection{Hogwild Hartigan Runtime and Quality}

In this subsection we discuss the runtime and quality of clustering upon termination for various implementations of Hogwild Hartigan and Online Hartigan. Both algorithms were tested on CPU using the Numba Python library and on GPU using the JAX Python library \citep{jax2018github}, with the primary benchmark we compare against being the CPU Fortran Online Hartigan implementation. In all of our experiments we set the heuristic parameter $q$ to $\lceil 1/p^2 \rceil$ if $p > 0.33$ and $10$ otherwise. This represents the number of consecutive iterations with no reassignments before a full Simultaneous Hartigan convergence check is done. We placed an iteration cap of 1000 on Hogwild Hartigan, although it was not reached in this experiment. As previously noted, all algorithms run in double precision.

\par All implementations in our experiment were tested against an identical grid of synthetic datasets and starting partitions. Starting partitions are generated by selecting $K$ random samples to act as centroids, and then assigning all samples to their nearest centroid according to Lloyd's algorithm (Equation \ref{eq:lloyd-reassignment}); we discuss a different initialization technique in Appendix \ref{sec:random-partition-appendix}. We used a set of 135 regimes, with $d \in \{100, 1000, 10000\}$, $K \in \{4, 8, 16\}$, $n$ spanning 15 select values between 32 and 10000, and holding constant $\tau^2 = 1$ and $\sigma^2 = 10$. 100 datasets were generated per regime utilizing Model \ref{mod:gmm2}, with each dataset being tested on 50 different starting partitions. We call the run of a single implementation, at a single proportion, on a single starting partition within a dataset a \textit{trial}.
\par The selection of mini-batches was not necessarily identical across languages, but is fully deterministic and reproducible. We test Hogwild Hartigan across proportion $p \in \{0.25, 0.5, 0.75, 0.9\}$, excluding proportions equal to or exceeding $1-\frac{K}{n}$ in the necessary regimes. In our figures, we only show results for $p = 0.25$ as this covers every regime; however, in experiments with different proportions we did not find large variability in quality, and we found variability of up to $2.98$ times in runtime. 
 
We provide more detailed comparisons between proportions in Appendix \ref{sec:minibatch-across-p-appendix}. The Numba and Fortran CPU-based implementations were run on AMD EPYC 9655 (Turin). The JAX GPU-based implementations were run on NVIDIA H200 with the associated CPUs being Intel Xeon Gold 6542Y (Emerald Rapids).

\subsubsection{Runtime}
Algorithm runtime to convergence is measured from the beginning of the initialization step to termination. Generation of data and JIT compilation runs for Numba and JAX are not included in the runtime. Individual iteration runtime statistics, which we report for implementations of Hogwild Hartigan, are calculated by timing convergence starting from after the initialization step and dividing by the number of Hogwild Hartigan iterations. Individual epoch runtime statistics, which we report for implementations of Online Hartigan, are calculated by timing convergence starting after the initialization step and dividing by the number of epochs, except for the CPU Fortran Online Hartigan benchmark. The CPU Fortran Online Hartigan benchmark uses a two-stage outer loop: an optimal-transfer step over all $n$ points, followed, unless that step converged, by repeated quick-transfer sweeps that test each point only against its recorded runner-up cluster. The optimal-transfer step is the stage that corresponds to one online epoch, so it is the one we time for single-epoch runtimes, though convergence runtimes include both loops.

\par
\begin{figure}[H]
    \centering
    \includegraphics[width=1\linewidth]{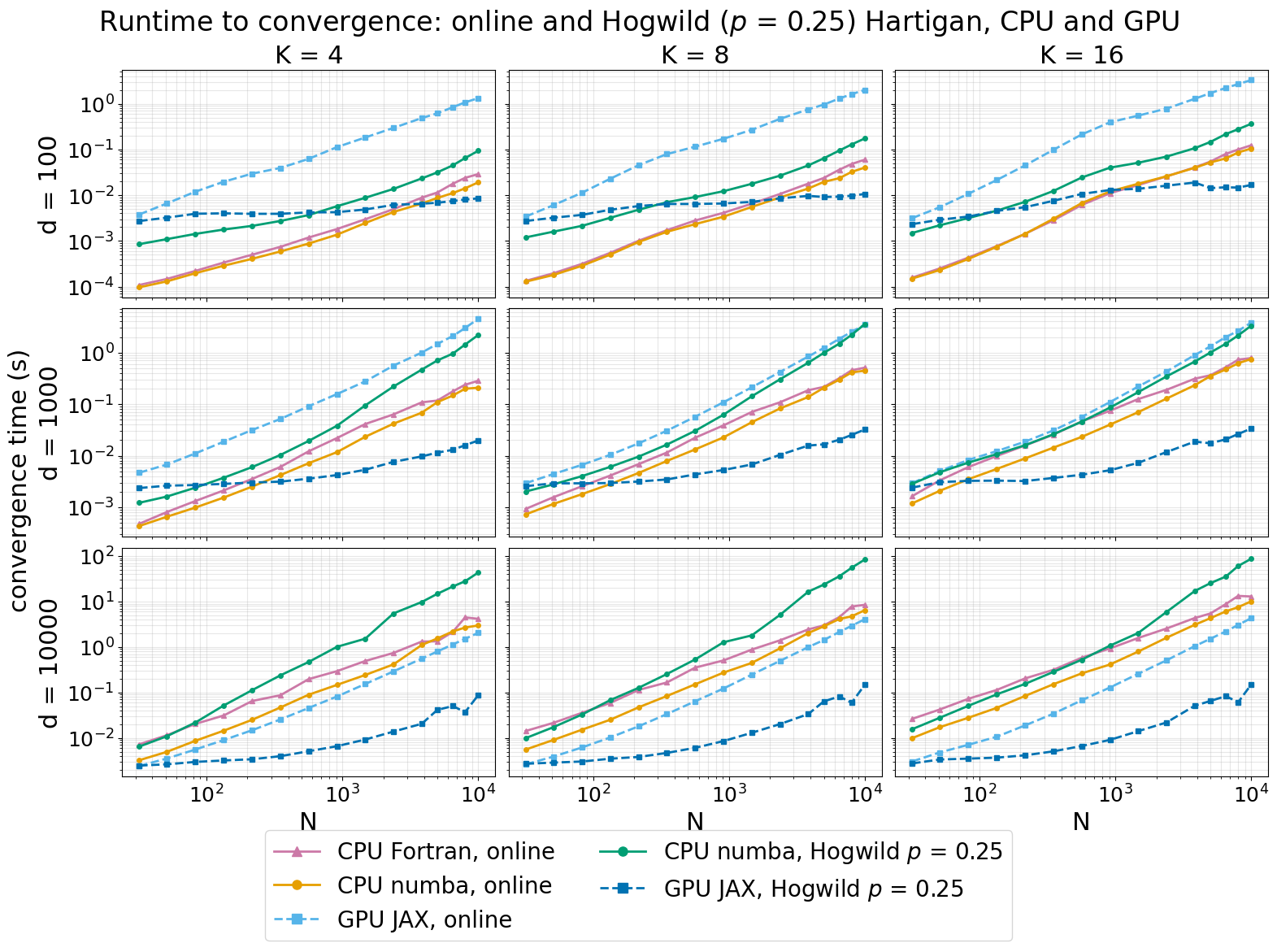}
    \caption{Runtime to convergence for Hogwild Hartigan at $p=0.25$ and Online Hartigan, for implementations we wrote in Numba on CPU and JAX on GPU, with the CPU Fortran Online Hartigan implementation as the primary benchmark we compare against. Solid lines indicate an algorithm that ran on CPU, and dashed lines indicate one that ran on GPU. The values for each implementation presented in this figure were calculated by taking the mean runtime of the 5000 trials each regime was tested on. All implementations and proportions were tested against identical datasets and starting partitions. In large and high-dimensional datasets, GPU Hogwild Hartigan substantially outperforms all other implementations. In small and low-dimensional datasets, CPU Numba Online Hartigan appears to be fastest.}
    \label{fig:runtime-to-convergence}
\end{figure}

In Figure \ref{fig:runtime-to-convergence}, we present the mean empirical runtime per regime observed across the regime parameters $(d, K, n)$ for our implementations of Hogwild Hartigan and Online Hartigan, both in Numba CPU and JAX on GPU. We use the CPU Fortran Online Hartigan implementation as a benchmark to compare against. GPU Hogwild Hartigan, at $p = 0.25$, is the fastest implementation in higher dimensions and on large datasets, which are the most computationally demanding. Whereas all CPU implementations and the GPU Online Hartigan implementation get much slower as $n$ increases, GPU Hogwild Hartigan runtimes grow more slowly in the regimes we tested. 

While we only show results for $p = 0.25$, this proportion is typically around twice as slow as $p = 0.75$. At $p = 0.75$ and in the more computationally intense regimes tested here, Hogwild Hartigan exhibited runtime speedups (on GPU vs. traditional CPU) ranging from 83-to-361 fold. The Numba implementation of Hogwild Hartigan was not the fastest on any dataset in this experiment.

\par
\begin{figure}[H]
    \centering
    \includegraphics[width=1\linewidth]{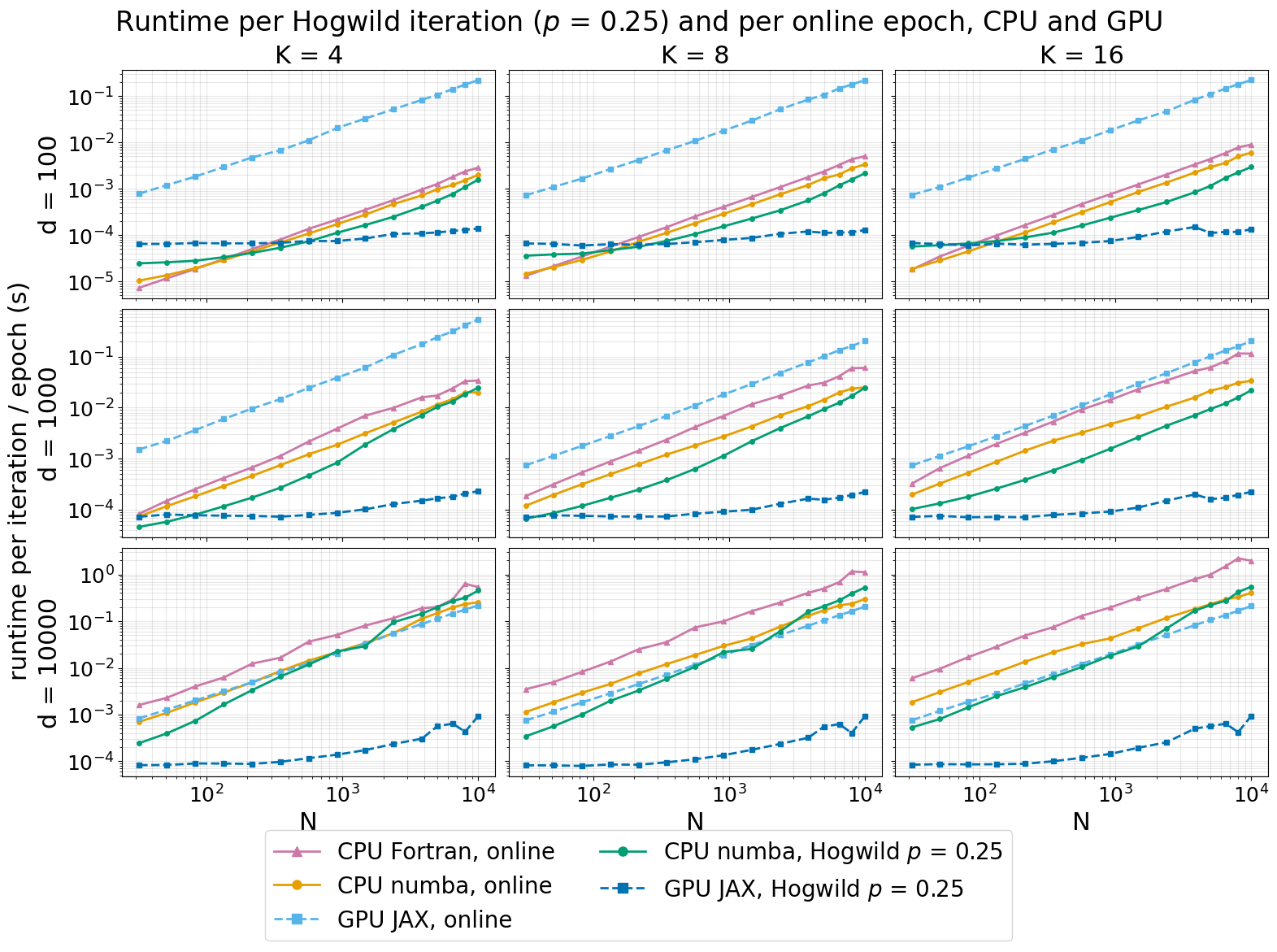}
    \caption{Single iteration runtime for Online Hartigan and Hogwild Hartigan ($p = 0.25$) for implementations in Numba on CPU and JAX on GPU, with a full pass of the CPU Fortran Online Hartigan as a benchmark. Consistent with results observed in Figure \ref{fig:runtime-to-convergence}, GPU Hogwild Hartigan becomes substantially faster than other algorithms and implementations as the number of computations rises.}
    \label{fig:runtime-per-it}
\end{figure}

 In Figure \ref{fig:runtime-per-it}, we present the empirical mean runtime for a single iteration of Hogwild Hartigan at $p = 0.25$ compared with an epoch of Online Hartigan, using the same format as in Figure \ref{fig:runtime-to-convergence}. All GPU Hogwild Hartigan proportions appear to run at nearly the same speed at the single iteration level: the largest slowdown is 2.22x the time from $p = 0.25$ to $p = 0.9$ at $d = 10{,}000; \space n = 51; \space K = 4$. Even large proportions like $p = 0.9$, which sample the vast majority of data, are orders of magnitude faster than the CPU implementations of Online Hartigan in high-dimensional, large datasets. These observations are consistent with what we observe for convergence runtime.

\subsubsection{Quality}
Clustering quality is measured using the SSE as well as the Normalized Mutual Information (NMI), which measures how accurately the final clustering recovered the ground-truth clustering. NMI is measured on a 0 to 1 scale, where 1 is perfect recovery, and 0 indicates no shared information. 

\par We surveyed 135 regimes, as in the runtime experiment, considering the exact same 100 datasets per regime and 50 random starting partitions per dataset. In this experiment, we consider only CPU Fortran Online Hartigan, the JAX GPU implementation of Hogwild Hartigan at $p \in \{0.25, 0.5, 0.75, 0.9 \}$, and an implementation of Lloyd's algorithm in JAX as a benchmark. We report our quality findings using the NMI, computed with scikit-learn \citep{scikit-learn}.

\par In Table \ref{tab:quality_mean_of_50}, we report the mean NMI for selected regimes, for each implementation, calculated by averaging the NMI of all 5000 trials run for each regime. We also report the standard deviation in the 100 per-dataset mean NMIs for each regime. For each regime, we also show the mean of differences between Hogwild Hartigan and Online Hartigan based off the mean NMI per dataset, plus-or-minus one standard deviation of the differences. In this table, we only present Hogwild Hartigan results for $p = 0.25$, but we observe no substantial disagreements in Hogwild Hartigan clustering quality across proportions; further details are provided in Appendix \ref{sec:minibatch-across-p-appendix}. 
\par Quality disagreements between Hogwild Hartigan and Online Hartigan are small, with the largest mean difference in the entire experiment being 0.0180 for $p = 0.9, d = 100, n = 51, K = 4$. Lloyd's algorithm did not achieve a higher average NMI than the Online Hartigan and Hogwild Hartigan algorithms in any regime tested in this experiment.

\begin{table}[H]
\centering
\small
\setlength{\tabcolsep}{4pt}
\caption{NMI of 5000 trials per regime for selected regimes. The last column shows the difference in NMI between Hogwild Hartigan and CPU Fortran Online Hartigan.
We report Hogwild Hartigan's statistics only at $p = 0.25$, but we found little disagreement between proportions. Online Hartigan and Hogwild Hartigan differ little, with the mean difference exceeding 0.01 NMI only eight times in our experiment including all tested $p$, with Hogwild Hartigan outperforming CPU Fortran Online Hartigan in the exceptions.}

\label{tab:quality_mean_of_50}
\begin{tabular}{rrrcccc}
\toprule
$d$ & $n$ & $K$ & Online (Fortran) & Hogwild ($p = 0.25$) & Lloyd & HW $-$ O (Mean Difference) \\
\midrule
  $100$ & $565$ & $4$ & $0.8413 \pm 0.0364$ & $0.8410 \pm 0.0367$ & $0.8064 \pm 0.0374$ & $-0.0003 \pm 0.0061$ \\
   &  & $8$ & $0.7505 \pm 0.0388$ & $0.7507 \pm 0.0391$ & $0.5970 \pm 0.0531$ & $+0.0002 \pm 0.0078$ \\
   &  & $16$ & $0.5072 \pm 0.0564$ & $0.5067 \pm 0.0557$ & $0.2799 \pm 0.0249$ & $-0.0005 \pm 0.0079$ \\
  \cmidrule(l){2-7}
   & $2{,}378$ & $4$ & $0.8569 \pm 0.0260$ & $0.8561 \pm 0.0259$ & $0.8505 \pm 0.0255$ & $-0.0008 \pm 0.0034$ \\
   &  & $8$ & $0.8022 \pm 0.0249$ & $0.8016 \pm 0.0250$ & $0.7833 \pm 0.0254$ & $-0.0006 \pm 0.0035$ \\
   &  & $16$ & $0.7250 \pm 0.0221$ & $0.7243 \pm 0.0222$ & $0.6735 \pm 0.0261$ & $-0.0007 \pm 0.0043$ \\
  \cmidrule(l){2-7}
   & $10{,}000$ & $4$ & $0.8618 \pm 0.0251$ & $0.8616 \pm 0.0250$ & $0.8607 \pm 0.0249$ & $-0.0002 \pm 0.0016$ \\
   &  & $8$ & $0.8116 \pm 0.0217$ & $0.8111 \pm 0.0214$ & $0.8075 \pm 0.0210$ & $-0.0005 \pm 0.0022$ \\
   &  & $16$ & $0.7528 \pm 0.0187$ & $0.7519 \pm 0.0184$ & $0.7437 \pm 0.0187$ & $-0.0009 \pm 0.0021$ \\
\midrule
  $1{,}000$ & $565$ & $4$ & $0.9609 \pm 0.0112$ & $0.9593 \pm 0.0116$ & $0.9349 \pm 0.0147$ & $-0.0016 \pm 0.0062$ \\
   &  & $8$ & $0.9476 \pm 0.0065$ & $0.9481 \pm 0.0061$ & $0.9011 \pm 0.0091$ & $+0.0005 \pm 0.0042$ \\
   &  & $16$ & $0.9567 \pm 0.0035$ & $0.9572 \pm 0.0038$ & $0.8311 \pm 0.0103$ & $+0.0005 \pm 0.0025$ \\
  \cmidrule(l){2-7}
   & $2{,}378$ & $4$ & $0.9618 \pm 0.0122$ & $0.9599 \pm 0.0117$ & $0.9523 \pm 0.0123$ & $-0.0019 \pm 0.0048$ \\
   &  & $8$ & $0.9483 \pm 0.0066$ & $0.9476 \pm 0.0065$ & $0.9367 \pm 0.0074$ & $-0.0007 \pm 0.0033$ \\
   &  & $16$ & $0.9507 \pm 0.0037$ & $0.9501 \pm 0.0034$ & $0.9254 \pm 0.0048$ & $-0.0006 \pm 0.0024$ \\
  \cmidrule(l){2-7}
   & $10{,}000$ & $4$ & $0.9661 \pm 0.0118$ & $0.9634 \pm 0.0126$ & $0.9614 \pm 0.0121$ & $-0.0027 \pm 0.0045$ \\
   &  & $8$ & $0.9518 \pm 0.0058$ & $0.9489 \pm 0.0056$ & $0.9489 \pm 0.0062$ & $-0.0030 \pm 0.0034$ \\
   &  & $16$ & $0.9503 \pm 0.0036$ & $0.9480 \pm 0.0037$ & $0.9430 \pm 0.0043$ & $-0.0024 \pm 0.0018$ \\
\midrule
  $10{,}000$ & $565$ & $4$ & $0.9554 \pm 0.0128$ & $0.9576 \pm 0.0123$ & $0.9180 \pm 0.0145$ & $+0.0021 \pm 0.0086$ \\
   &  & $8$ & $0.9410 \pm 0.0061$ & $0.9440 \pm 0.0060$ & $0.8802 \pm 0.0093$ & $+0.0029 \pm 0.0056$ \\
   &  & $16$ & $0.9435 \pm 0.0042$ & $0.9477 \pm 0.0037$ & $0.8284 \pm 0.0106$ & $+0.0042 \pm 0.0030$ \\
  \cmidrule(l){2-7}
   & $2{,}378$ & $4$ & $0.9564 \pm 0.0119$ & $0.9558 \pm 0.0122$ & $0.9441 \pm 0.0123$ & $-0.0006 \pm 0.0078$ \\
   &  & $8$ & $0.9403 \pm 0.0066$ & $0.9417 \pm 0.0069$ & $0.9237 \pm 0.0067$ & $+0.0014 \pm 0.0047$ \\
   &  & $16$ & $0.9370 \pm 0.0049$ & $0.9396 \pm 0.0050$ & $0.9027 \pm 0.0066$ & $+0.0026 \pm 0.0033$ \\
  \cmidrule(l){2-7}
   & $10{,}000$ & $4$ & $0.9586 \pm 0.0112$ & $0.9559 \pm 0.0114$ & $0.9535 \pm 0.0095$ & $-0.0027 \pm 0.0089$ \\
   &  & $8$ & $0.9415 \pm 0.0068$ & $0.9405 \pm 0.0062$ & $0.9364 \pm 0.0066$ & $-0.0010 \pm 0.0044$ \\
   &  & $16$ & $0.9374 \pm 0.0045$ & $0.9374 \pm 0.0040$ & $0.9228 \pm 0.0047$ & $-0.0000 \pm 0.0039$ \\
\bottomrule
\end{tabular}
\end{table}

\par For each dataset, we also consider the final NMI for the starting partition that yields the smallest SSE upon convergence. In Table \ref{tab:quality_bestof50}, we report the mean of all such NMIs per regime for the same selected regimes as Table \ref{tab:quality_mean_of_50}. In each regime, we also report the associated standard deviation of NMIs when selected for in this manner, as well as the mean of differences between Hogwild Hartigan and Online Hartigan. The differences between Hogwild Hartigan clustering and Online Hartigan remain small.

Selecting the best of 50 starting partitions by SSE raises Lloyd's mean NMI substantially (e.g. from 0.2799 to 0.3367 at $d = 100, n = 565, K = 16$). As in Table \ref{tab:quality_mean_of_50}, we only present results for Hogwild Hartigan at $p = 0.25$, but we continue to observe only small differences in quality across proportions.

\begin{table}[H]
\centering
\small
\setlength{\tabcolsep}{4pt}
\caption{Average of the NMIs yielded by the best starting partition for each dataset in a regime for select regimes. The best starting partition is defined as the starting partition which yields the smallest SSE upon convergence. 
We also show the mean of differences between Hogwild Hartigan and CPU Fortran Online Hartigan's best starting partition for each dataset in a regime, plus-or-minus standard deviation of the differences. Hogwild Hartigan and CPU Fortran Online Hartigan yield similar NMIs, with Lloyd's algorithm joining them as well in most regimes.
}
\label{tab:quality_bestof50}
\begin{tabular}{rrrcccc}
\toprule
$d$ & $n$ & $K$ & Online (Fortran) & Hogwild ($p = 0.25$) & Lloyd & HW $-$ O (Mean Difference) \\
\midrule
  $100$ & $565$ & $4$ & $0.8489 \pm 0.0370$ & $0.8489 \pm 0.0370$ & $0.8487 \pm 0.0380$ & $+0.0000 \pm 0.0000$ \\
   &  & $8$ & $0.7733 \pm 0.0378$ & $0.7733 \pm 0.0376$ & $0.7367 \pm 0.0522$ & $-0.0001 \pm 0.0021$ \\
   &  & $16$ & $0.5769 \pm 0.0629$ & $0.5767 \pm 0.0680$ & $0.3367 \pm 0.0407$ & $-0.0001 \pm 0.0282$ \\
  \cmidrule(l){2-7}
   & $2{,}378$ & $4$ & $0.8594 \pm 0.0269$ & $0.8594 \pm 0.0269$ & $0.8598 \pm 0.0268$ & $+0.0000 \pm 0.0000$ \\
   &  & $8$ & $0.8080 \pm 0.0258$ & $0.8080 \pm 0.0259$ & $0.8072 \pm 0.0262$ & $-0.0000 \pm 0.0002$ \\
   &  & $16$ & $0.7392 \pm 0.0223$ & $0.7394 \pm 0.0221$ & $0.7326 \pm 0.0230$ & $+0.0003 \pm 0.0021$ \\
  \cmidrule(l){2-7}
   & $10{,}000$ & $4$ & $0.8623 \pm 0.0254$ & $0.8623 \pm 0.0254$ & $0.8622 \pm 0.0253$ & $+0.0000 \pm 0.0000$ \\
   &  & $8$ & $0.8132 \pm 0.0218$ & $0.8131 \pm 0.0218$ & $0.8131 \pm 0.0217$ & $-0.0000 \pm 0.0000$ \\
   &  & $16$ & $0.7563 \pm 0.0188$ & $0.7562 \pm 0.0189$ & $0.7561 \pm 0.0186$ & $-0.0001 \pm 0.0005$ \\
\midrule
  $1{,}000$ & $565$ & $4$ & $1.0000 \pm 0.0000$ & $1.0000 \pm 0.0000$ & $1.0000 \pm 0.0000$ & $+0.0000 \pm 0.0000$ \\
   &  & $8$ & $1.0000 \pm 0.0000$ & $1.0000 \pm 0.0000$ & $0.9996 \pm 0.0042$ & $+0.0000 \pm 0.0000$ \\
   &  & $16$ & $0.9987 \pm 0.0050$ & $0.9991 \pm 0.0043$ & $0.9458 \pm 0.0165$ & $+0.0004 \pm 0.0059$ \\
  \cmidrule(l){2-7}
   & $2{,}378$ & $4$ & $1.0000 \pm 0.0000$ & $1.0000 \pm 0.0000$ & $1.0000 \pm 0.0000$ & $+0.0000 \pm 0.0000$ \\
   &  & $8$ & $1.0000 \pm 0.0000$ & $1.0000 \pm 0.0000$ & $1.0000 \pm 0.0000$ & $+0.0000 \pm 0.0000$ \\
   &  & $16$ & $0.9951 \pm 0.0093$ & $0.9957 \pm 0.0088$ & $0.9818 \pm 0.0084$ & $+0.0007 \pm 0.0108$ \\
  \cmidrule(l){2-7}
   & $10{,}000$ & $4$ & $1.0000 \pm 0.0000$ & $1.0000 \pm 0.0000$ & $1.0000 \pm 0.0000$ & $+0.0000 \pm 0.0000$ \\
   &  & $8$ & $1.0000 \pm 0.0000$ & $1.0000 \pm 0.0000$ & $1.0000 \pm 0.0000$ & $+0.0000 \pm 0.0000$ \\
   &  & $16$ & $0.9942 \pm 0.0101$ & $0.9951 \pm 0.0095$ & $0.9921 \pm 0.0104$ & $+0.0009 \pm 0.0109$ \\
\midrule
  $10{,}000$ & $565$ & $4$ & $1.0000 \pm 0.0000$ & $1.0000 \pm 0.0000$ & $1.0000 \pm 0.0000$ & $+0.0000 \pm 0.0000$ \\
   &  & $8$ & $1.0000 \pm 0.0000$ & $1.0000 \pm 0.0000$ & $0.9962 \pm 0.0140$ & $+0.0000 \pm 0.0000$ \\
   &  & $16$ & $0.9924 \pm 0.0103$ & $0.9945 \pm 0.0093$ & $0.9433 \pm 0.0170$ & $+0.0022 \pm 0.0130$ \\
  \cmidrule(l){2-7}
   & $2{,}378$ & $4$ & $1.0000 \pm 0.0000$ & $1.0000 \pm 0.0000$ & $1.0000 \pm 0.0000$ & $+0.0000 \pm 0.0000$ \\
   &  & $8$ & $1.0000 \pm 0.0000$ & $1.0000 \pm 0.0000$ & $1.0000 \pm 0.0000$ & $+0.0000 \pm 0.0000$ \\
   &  & $16$ & $0.9879 \pm 0.0112$ & $0.9907 \pm 0.0110$ & $0.9706 \pm 0.0120$ & $+0.0028 \pm 0.0136$ \\
  \cmidrule(l){2-7}
   & $10{,}000$ & $4$ & $1.0000 \pm 0.0000$ & $1.0000 \pm 0.0000$ & $1.0000 \pm 0.0000$ & $+0.0000 \pm 0.0000$ \\
   &  & $8$ & $1.0000 \pm 0.0000$ & $1.0000 \pm 0.0000$ & $1.0000 \pm 0.0000$ & $+0.0000 \pm 0.0000$ \\
   &  & $16$ & $0.9878 \pm 0.0115$ & $0.9894 \pm 0.0116$ & $0.9813 \pm 0.0109$ & $+0.0016 \pm 0.0136$ \\
\bottomrule
\end{tabular}
\end{table}

\section{Discussion and Conclusion}

We have shown that the natural vectorization of Hartigan's algorithm experiences catastrophic failure in many regimes, rendering it highly unreliable. In contrast, we have also shown that a modified algorithm, Hogwild Hartigan, accomplishes the runtime goals of vectorization on GPU while yielding comparable results to Hartigan's algorithm in the regimes tested.

The experiments run in this report are all synthetic; we defer an analysis of real-world data to future work. All of our runtime and quality experiments also use only a signal-to-noise ratio of $0.1$, and two initialization techniques. We intend to broaden our experimental scope in future work.

\bibliographystyle{icml2026}
\bibliography{bib}

\appendix
\section{Simultaneous Hartigan in Low Dimension}
In this section we provide a more thorough discussion of Simultaneous Hartigan failure rates, particularly in low dimension. These results come from testing the same JAX implementation of Simultaneous Hartigan across a different grid of ($b, K, d, \tau^2/\sigma^2$). This new grid contains 14,896 regimes, each tested on 1000 datasets, as before. 

\subsection{Low Dimensional Failures} \label{sec:low-d-batch-hartigan-appendix}
\begin{figure}[H]
    \centering
    \includegraphics[width=1\linewidth]{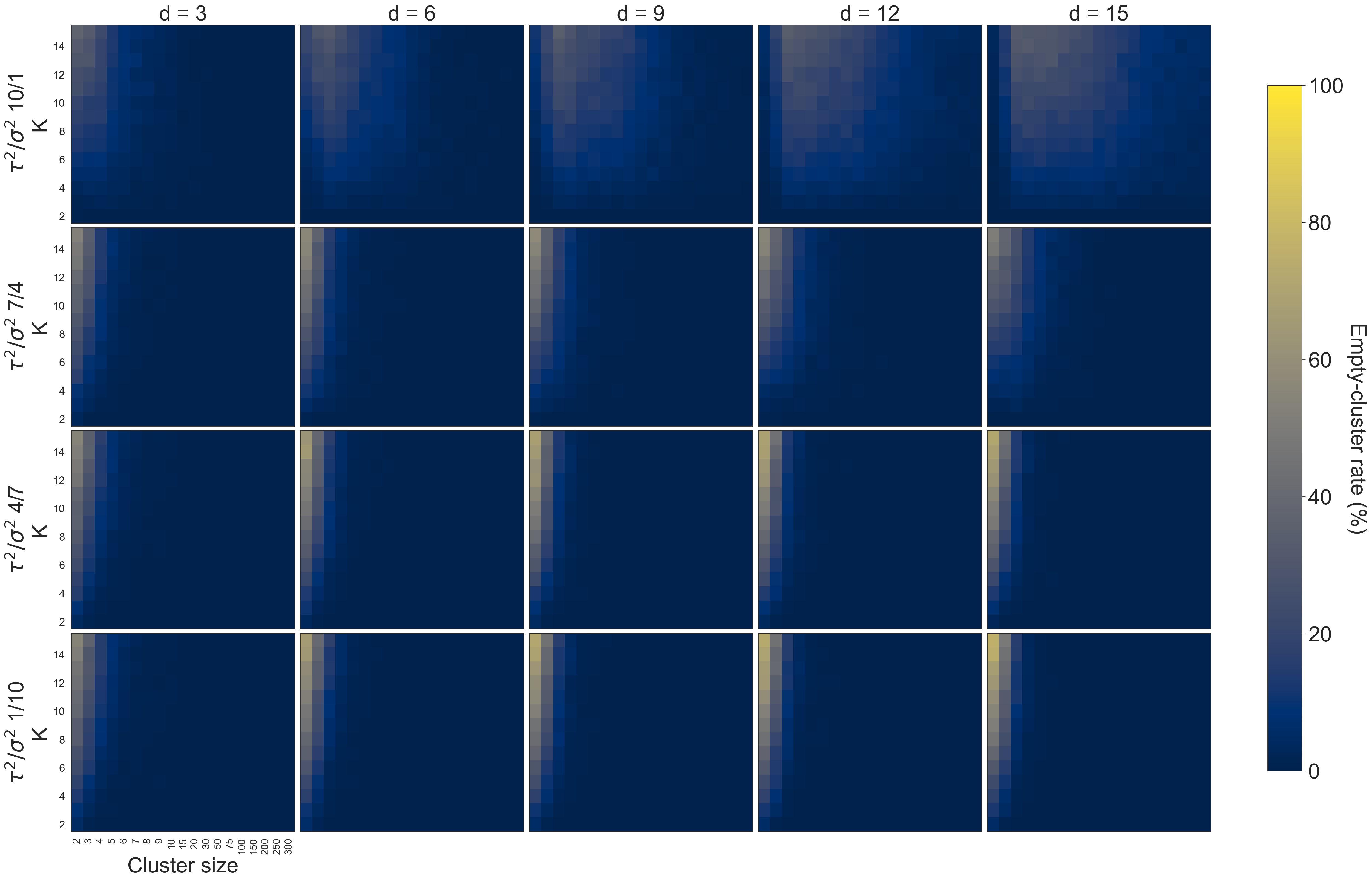}
     \caption{Empty cluster rate for Simultaneous Hartigan across $(b, K, d, \tau^2/\sigma^2)$ with synthetic data generated using Model \ref{mod:gmm1}. In these lower dimensions, small clusters with a low signal-to-noise ratio exhibited the highest amount of empty clusters by far, with some regimes exceeding 75\% incidence.}
    \label{fig:empty-clusters-low-d}
\end{figure}

In Figure \ref{fig:empty-clusters-low-d}, we present Simultaneous Hartigan's empirical empty cluster rate across the regime parameters $(b, K, d, \tau^2/\sigma^2)$, restricting our focus to small $d$. Empty clusters appear to occur most often in regimes with small and many ground-truth classes, or where there is a lot of noise and little signal.

This is intuitive, as smaller ground-truth classes lend themselves to smaller clusters, which have fewer points that need to be reassigned to become empty. In addition, the Hartigan weighted distance (Equation \ref{eq:hartigan:assignment}) tends to favor reassignments, especially in small clusters. If $x_i$ is currently assigned to $S_k^{(t)}$, and is considering reassignment to $S_{l}^{(t)}$, then if $|S_k^{(t)}| = m$ and $|S_{l}^{(t)}| = m^\prime$, Hartigan's algorithm, by definition, will accept the reassignment if and only if:

\begin{equation}
\frac{\|x_i - \mu(S_l^{(t)})\|^2}{\|x_i - \mu(S_k^{(t)})\|^2} < \frac{m/(m-1)}{m^\prime/(m^\prime+1)}.
\end{equation}

If $m = m^\prime$, we obtain the reassignment condition

\begin{equation}
    \frac{\|x_i - \mu(S_l^{(t)})\|^2}{\|x_i - \mu(S_k^{(t)})\|^2} < \frac{m+1}{m-1}
\end{equation}

for $m \geq 2$. The reassignment condition is loose for small $m$; if $m = 2$, then reassignment can occur even if $\|x_i - \mu(S_l^{(t)})\|^2$ is nearly 3 times larger than $\|x_i - \mu(S_k^{(t)})\|^2$. 

\par
\begin{figure}[H]
    \centering
    \includegraphics[width=1\linewidth]{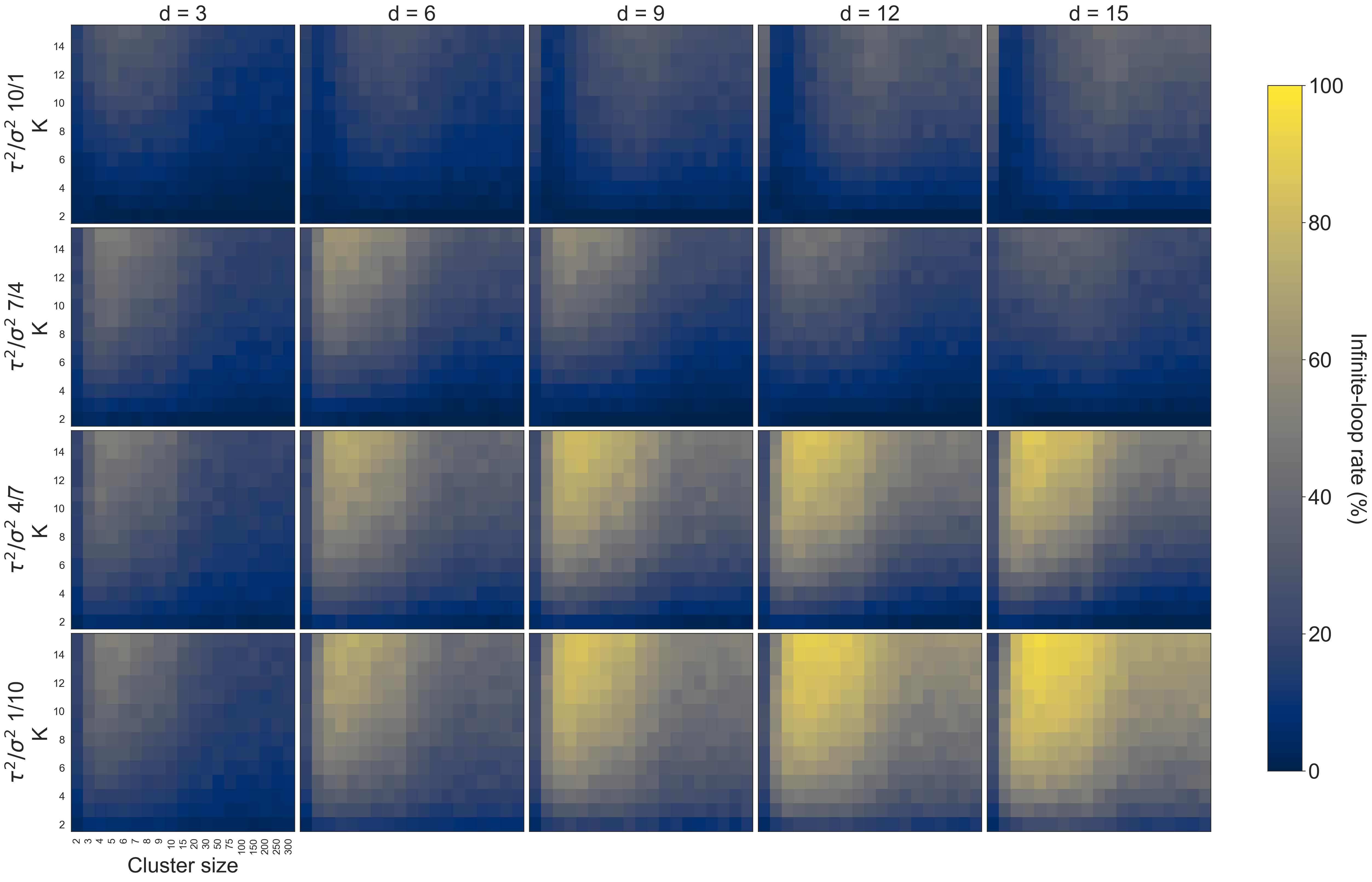}
    \caption{Infinite loop rate for Simultaneous Hartigan across the same parameters as Figure \ref{fig:infinite-loops-high-d}, but in lower dimension. The infinite loop rate appears to show more consistent trends than in higher dimension: the rate increases with both dimension and noise, and appears to not change with class size beyond around 50 or 75 points-per-class.}
    \label{fig:infinite-loops-low-d}
\end{figure}

 In Figure \ref{fig:infinite-loops-low-d} we present the infinite loop rate for Simultaneous Hartigan in low dimension. The results here show clearer trends than in high dimension. Infinite loop rates appear to increase with dimension and noise. The infinite loop rate initially increases with ground-truth class size, usually peaking at 5 or 6 samples-per-class, but then begins to decrease, appearing to approach an asymptote at around 50 or 75 samples-per-class.

\section{Hogwild Hartigan Across Proportion} \label{sec:minibatch-across-p-appendix}
\begin{figure}[H]
    \centering
    \includegraphics[width=1\linewidth]{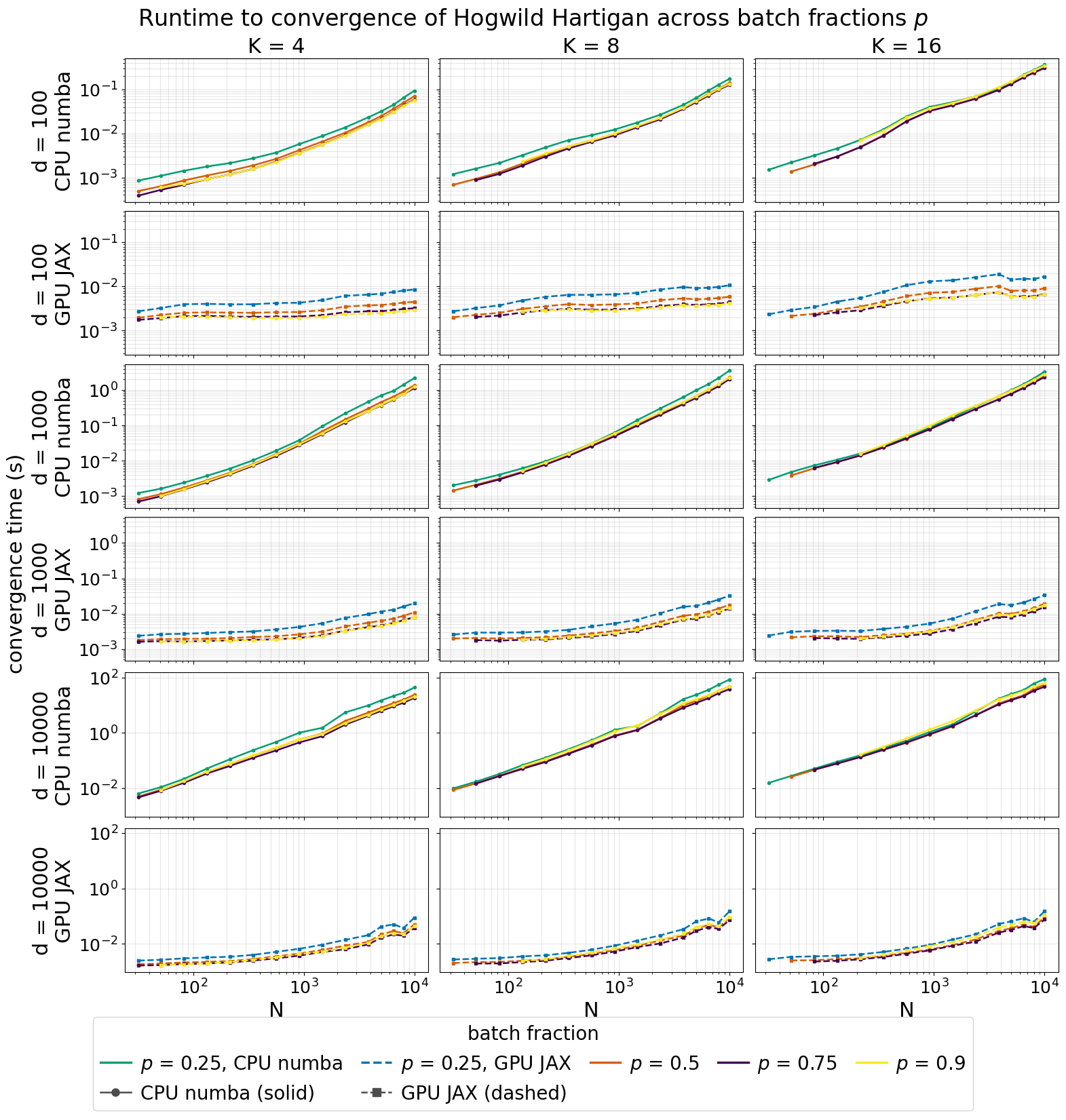}
    \caption{Hogwild Hartigan runtime to convergence for $p \in \{0.25, 0.5, 0.75, 0.9\}$ across CPU Numba (solid lines) and GPU JAX (dashed lines). Runtime does not substantially change across proportion, typically only ever differing by about two times. On GPU, $p=0.75$ converged fastest on average in 65 of the 111 regimes where all four proportions were tested, and $p=0.9$ did so in the remaining 46}
    \label{fig:runtime-by-p}
\end{figure}

In Figure \ref{fig:runtime-by-p} we show the runtime to convergence for Hogwild Hartigan in both CPU Numba, which are indicated in solid lines, and GPU JAX, which are dashed, across $p \in \{0.25, 0.5, 0.75, 0.9\}$. The proportion makes little impact on the convergence time, although $p = 0.75$ and $p = 0.9$ are typically fastest. The largest single difference between proportions was 2.98x speedup of $p=0.9$ over $p = 0.25$ for a GPU run in the regime $n = 10000, d = 100, K =4$.

\par
\begin{figure}[H]
    \centering    \includegraphics[width=1\linewidth]{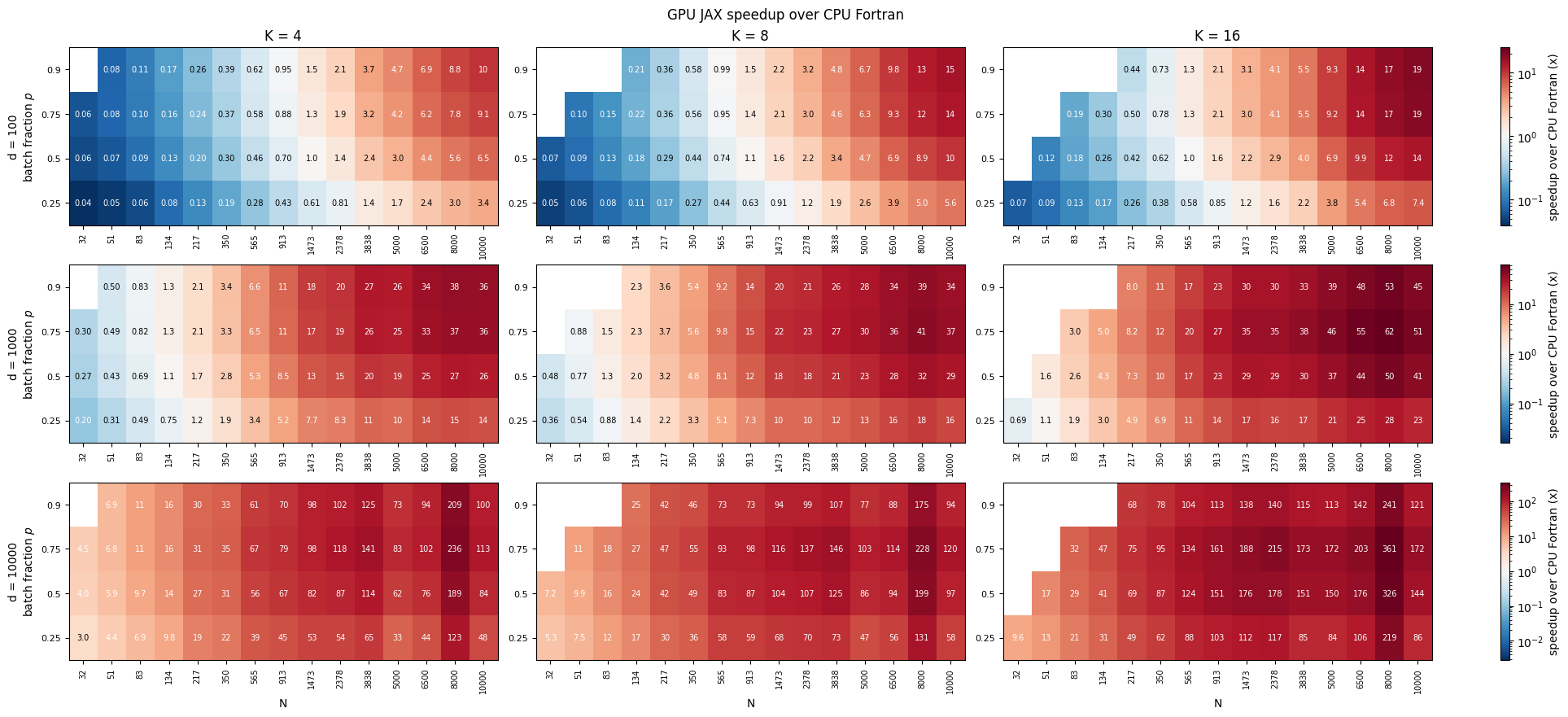}
     \caption{Heatmap of speedup of GPU Hogwild Hartigan at various $p$ over the CPU Fortran Online Hartigan benchmark. Data is from the runtime experiment discussed in Section 5.2. Numbers are calculated for each regime by taking the mean of the per-dataset ratio of CPU Fortran Online Hartigan runtime to GPU Hogwild Hartigan runtime. Stronger shades of red indicate a larger speedup of Hogwild Hartigan over Online Hartigan; blues indicate that Online Hartigan was faster. GPU Hogwild Hartigan makes improvements exceeding 300 times in some cases, and is, in this experiment, always faster in larger, higher-dimensional datasets. The fastest proportions were again 0.75 and 0.9.}
    \label{fig:heatmap-runtime}
\end{figure}

 In Figure \ref{fig:heatmap-runtime} we show the speedup of our GPU Hogwild Hartigan implementation for $p \in \{0.25, 0.5, 0.75, 0.9\}$ over the CPU Fortran Online Hartigan implementation for the runtime experiment outlined in Section 5.2. For each dataset we take the ratio of CPU Fortran Online Hartigan's mean runtime over its 50 starting partitions to that of GPU Hogwild Hartigan, and report the mean of these ratios over the 100 datasets in each regime, for every tested proportion. Hogwild Hartigan often makes runtime improvements exceeding two orders of magnitude in the computationally intense regimes of high dimension and large data size. We again notice that higher proportions like $0.75$ and $0.9$ make the largest improvements.

\par In Table \ref{tab:quality_by_batch_fraction_mean} we show the mean NMI of 5000 trials per regime, for select regimes, at various Hogwild Hartigan proportions. Data comes from the same experiment described in Section 5.2. The errors in this table, similar to Table \ref{tab:quality_mean_of_50}, are one standard deviation in the mean NMI of the datasets run under the particular regime. Hogwild Hartigan does not appear to measurably vary in the NMI, with different proportions often agreeing within the fourth decimal place.

\begin{table}[H]
\centering
\small
\setlength{\tabcolsep}{4pt}
\caption{Hogwild Hartigan clustering quality across batch proportions. Each cell is the mean NMI over the 5000 trials the particular regime was tested on. These values are reported plus-or-minus one standard deviation across the 100 per-dataset means . No row varies by more than 0.009 across $p$.}
\label{tab:quality_by_batch_fraction_mean}
\begin{tabular}{rrrcccc}
\toprule
$d$ & $n$ & $K$ & $p = 0.25$ & $p = 0.5$ & $p = 0.75$ & $p = 0.9$ \\
\midrule
  $100$ & $565$ & $4$ & $0.8410 \pm 0.0367$ & $0.8402 \pm 0.0371$ & $0.8405 \pm 0.0371$ & $0.8401 \pm 0.0371$ \\
   &  & $8$ & $0.7507 \pm 0.0391$ & $0.7503 \pm 0.0400$ & $0.7503 \pm 0.0383$ & $0.7507 \pm 0.0381$ \\
   &  & $16$ & $0.5067 \pm 0.0557$ & $0.5089 \pm 0.0557$ & $0.5121 \pm 0.0560$ & $0.5155 \pm 0.0553$ \\
  \cmidrule(l){2-7}
   & $2{,}378$ & $4$ & $0.8561 \pm 0.0259$ & $0.8564 \pm 0.0259$ & $0.8558 \pm 0.0263$ & $0.8556 \pm 0.0259$ \\
   &  & $8$ & $0.8016 \pm 0.0250$ & $0.8004 \pm 0.0249$ & $0.8003 \pm 0.0248$ & $0.8002 \pm 0.0245$ \\
   &  & $16$ & $0.7243 \pm 0.0222$ & $0.7236 \pm 0.0217$ & $0.7232 \pm 0.0221$ & $0.7237 \pm 0.0217$ \\
  \cmidrule(l){2-7}
   & $10{,}000$ & $4$ & $0.8616 \pm 0.0250$ & $0.8616 \pm 0.0249$ & $0.8615 \pm 0.0251$ & $0.8615 \pm 0.0250$ \\
   &  & $8$ & $0.8111 \pm 0.0214$ & $0.8107 \pm 0.0213$ & $0.8104 \pm 0.0214$ & $0.8104 \pm 0.0214$ \\
   &  & $16$ & $0.7519 \pm 0.0184$ & $0.7516 \pm 0.0186$ & $0.7512 \pm 0.0186$ & $0.7514 \pm 0.0183$ \\
\midrule
  $1{,}000$ & $565$ & $4$ & $0.9593 \pm 0.0116$ & $0.9583 \pm 0.0106$ & $0.9582 \pm 0.0111$ & $0.9573 \pm 0.0114$ \\
   &  & $8$ & $0.9481 \pm 0.0061$ & $0.9483 \pm 0.0059$ & $0.9471 \pm 0.0060$ & $0.9472 \pm 0.0059$ \\
   &  & $16$ & $0.9572 \pm 0.0038$ & $0.9572 \pm 0.0035$ & $0.9570 \pm 0.0038$ & $0.9568 \pm 0.0037$ \\
  \cmidrule(l){2-7}
   & $2{,}378$ & $4$ & $0.9599 \pm 0.0117$ & $0.9591 \pm 0.0122$ & $0.9580 \pm 0.0119$ & $0.9577 \pm 0.0117$ \\
   &  & $8$ & $0.9476 \pm 0.0065$ & $0.9476 \pm 0.0063$ & $0.9473 \pm 0.0062$ & $0.9473 \pm 0.0063$ \\
   &  & $16$ & $0.9501 \pm 0.0034$ & $0.9503 \pm 0.0036$ & $0.9500 \pm 0.0035$ & $0.9501 \pm 0.0034$ \\
  \cmidrule(l){2-7}
   & $10{,}000$ & $4$ & $0.9634 \pm 0.0126$ & $0.9630 \pm 0.0130$ & $0.9630 \pm 0.0127$ & $0.9627 \pm 0.0122$ \\
   &  & $8$ & $0.9489 \pm 0.0056$ & $0.9498 \pm 0.0057$ & $0.9501 \pm 0.0058$ & $0.9503 \pm 0.0060$ \\
   &  & $16$ & $0.9480 \pm 0.0037$ & $0.9489 \pm 0.0038$ & $0.9495 \pm 0.0038$ & $0.9496 \pm 0.0039$ \\
\midrule
  $10{,}000$ & $565$ & $4$ & $0.9576 \pm 0.0123$ & $0.9560 \pm 0.0117$ & $0.9542 \pm 0.0120$ & $0.9533 \pm 0.0118$ \\
   &  & $8$ & $0.9440 \pm 0.0060$ & $0.9421 \pm 0.0064$ & $0.9401 \pm 0.0067$ & $0.9382 \pm 0.0066$ \\
   &  & $16$ & $0.9477 \pm 0.0037$ & $0.9462 \pm 0.0040$ & $0.9438 \pm 0.0041$ & $0.9419 \pm 0.0042$ \\
  \cmidrule(l){2-7}
   & $2{,}378$ & $4$ & $0.9558 \pm 0.0122$ & $0.9557 \pm 0.0116$ & $0.9553 \pm 0.0122$ & $0.9536 \pm 0.0121$ \\
   &  & $8$ & $0.9417 \pm 0.0069$ & $0.9408 \pm 0.0067$ & $0.9405 \pm 0.0074$ & $0.9398 \pm 0.0065$ \\
   &  & $16$ & $0.9396 \pm 0.0050$ & $0.9389 \pm 0.0051$ & $0.9375 \pm 0.0055$ & $0.9363 \pm 0.0053$ \\
  \cmidrule(l){2-7}
   & $10{,}000$ & $4$ & $0.9559 \pm 0.0114$ & $0.9554 \pm 0.0105$ & $0.9567 \pm 0.0116$ & $0.9572 \pm 0.0109$ \\
   &  & $8$ & $0.9405 \pm 0.0062$ & $0.9394 \pm 0.0072$ & $0.9404 \pm 0.0066$ & $0.9403 \pm 0.0066$ \\
   &  & $16$ & $0.9374 \pm 0.0040$ & $0.9374 \pm 0.0045$ & $0.9368 \pm 0.0045$ & $0.9367 \pm 0.0042$ \\
\bottomrule
\end{tabular}
\end{table}

\section{Balanced Random Partition}\label{sec:random-partition-appendix}
In the main numerical results outlined in Section 5, all algorithms and implementations used the following initialization procedure: randomly choose $K$ samples to act as centroids for one Lloyd assignment step, and then apply the appropriate algorithm on the partition this generates. In addition, we consider now an initialization technique called \textit{Balanced Random Partition}, which generates a random balanced initial partition and then proceeds with clustering. We implement this initialization by generating a random ordering of the index set and then assigning blocks of $n/K$ adjacent indices to a given cluster, with leftover samples being assigned one each to the first $ n\bmod{K}$ clusters if $n/K$ is not an integer. In order to ensure that the initial partition is the same for each backend we use, the selection of the initial partition is always done in Python; this partition is then handed off to the appropriate implementation to cluster. The generation of the initial partition in Python is included in the final algorithm runtime regardless of the programming language the clustering itself runs under. The regimes, datasets, and structure of this runtime experiment are identical to the one in Section 5, the only difference being the initialization technique. 
There is also no CPU Fortran Online Hartigan benchmark available for Balanced Random Partition initialization;
quality metrics are therefore presented relative to our own CPU Numba Online Hartigan implementation. We will henceforth refer to the initialization technique outlined in Section 5 as \textit{Random Centroids}.

\begin{figure}[H]
    \centering
    \includegraphics[width=1\linewidth]{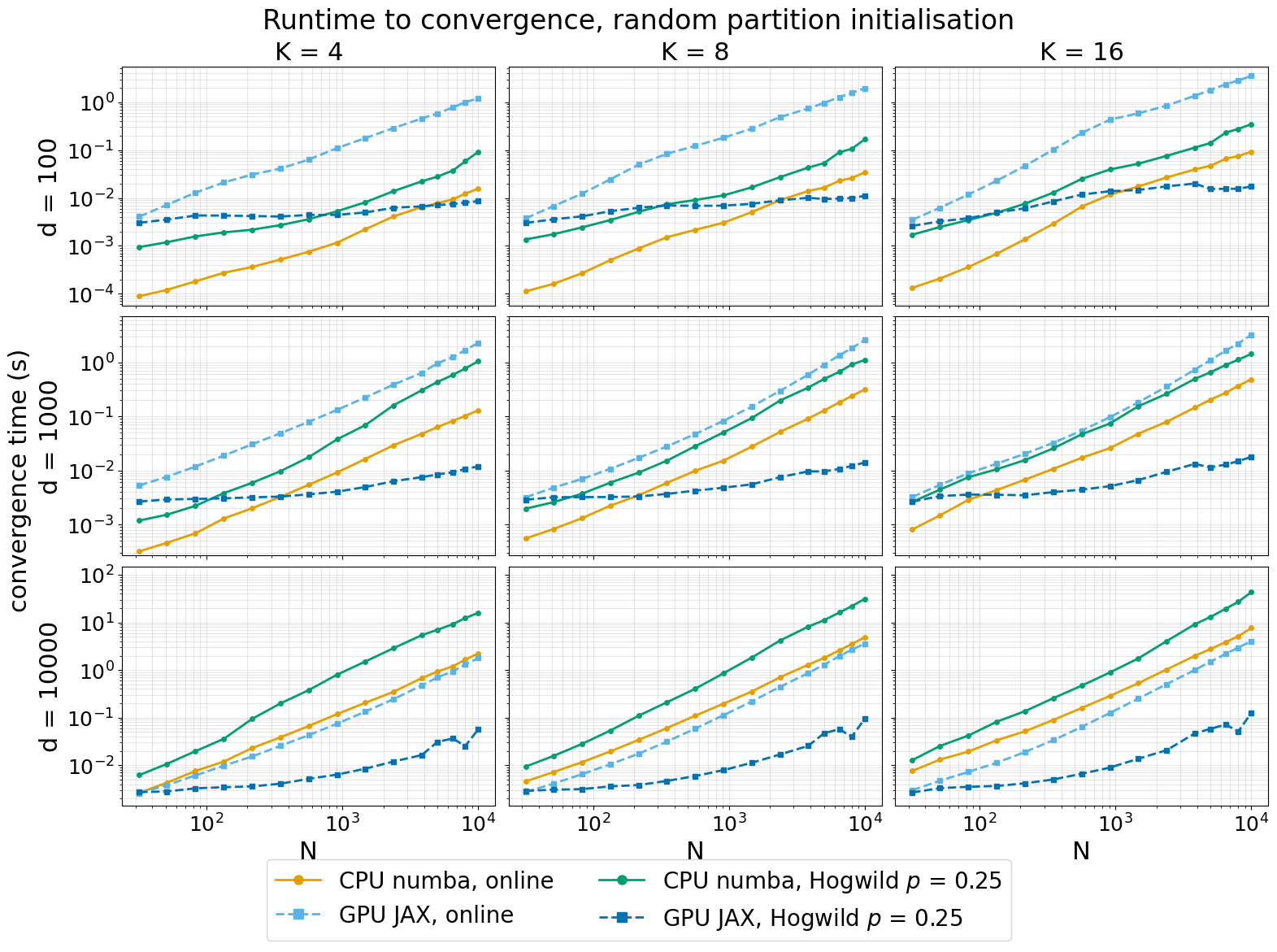}
    \caption{Runtime data for the Balanced Random Partition initialization. Datasets and regimes are identical to the main numerical experiment discussed in Section 5. The benchmark CPU Fortran Online Hartigan implementation was not considered because implementing a Balanced Random Partition initialization would require altering the original code. Balanced Random Partition appears to deviate little from Random Centroids in this experiment, with a typical 8 to 24\% difference.}
    \label{fig:random-partition-runtime}
\end{figure}

In Figure \ref{fig:random-partition-runtime} we show the runtime performance of the Balanced Random Partition initialization for Online Hartigan, as well as Hogwild Hartigan at $p = 0.25$, using the same CPU and GPU implementations as Figure \ref{fig:runtime-to-convergence}. We observe similar trends for runtime across $p$ for Balanced Random Partition as in Random Centroids. As mentioned, the datasets and regimes tested are identical to the runtime test outlined in Section 5. Balanced Random Partition shows modest deviation from the main numerical experiment run using Random Centroids; Balanced Random Partition's largest runtime deviation over Random Centroids is a three-fold speedup in one Numba run. A more typical deviation is 8 to 24\%.

In Table \ref{tab:quality_mean_of_50_rp} we show the mean NMIs for Balanced Random Partition. Since there is no CPU Fortran Online Hartigan benchmark, we report mean NMIs for our own CPU Numba Online Hartigan implementation. Each cell entry is the mean NMI of all 5000 trials per regime, given within plus-or-minus one standard deviation in the datasets' mean NMIs. For each regime, we also show the mean difference of mean NMIs per dataset between Hogwild Hartigan and CPU Numba Online Hartigan within the standard deviations of the differences. Hogwild Hartigan's mean NMI is not more than 0.0011 below Online Hartigan's anywhere in this experiment and exceeds it by more than 0.01 (up to 0.0241) in 34 of the 135 total tested regimes, all with $d \geq 1000$. In one regime, Lloyd's algorithm obtains a mean NMI as low as 0.0829 where Hogwild Hartigan scored 0.9799.

\begin{table}[H]
\centering
\small
\setlength{\tabcolsep}{4pt}
\caption{Clustering quality under Balanced Random Partition initialization for select regimes. Each cell is the mean NMI of all 5000 trials per regime plus-or-minus one standard deviation in the datasets' mean NMIs. The final column is the mean difference of mean NMIs per dataset between Hogwild Hartigan and Online Hartigan, plus-or-minus one standard deviation. All implementations ran on the same grid of starting partitions. Hogwild Hartigan is not worse than Online Hartigan by more than 0.0011 NMI in the mean difference in this experiment, and better by more than 0.01 NMI in 9 of the 27 regimes, all with $d \geq 1000$ and $n \geq 2378$.}

\label{tab:quality_mean_of_50_rp}
\begin{tabular}{rrrcccc}
\toprule
$d$ & $n$ & $K$ & Online (Numba) & Hogwild Hartigan ($p = 0.25$) & Lloyd & HW $-$ O (Mean Difference) \\
\midrule
  $100$ & $565$ & $4$ & $0.8450 \pm 0.0373$ & $0.8461 \pm 0.0374$ & $0.8248 \pm 0.0381$ & $+0.0011 \pm 0.0051$ \\
   &  & $8$ & $0.7536 \pm 0.0397$ & $0.7530 \pm 0.0394$ & $0.6056 \pm 0.0688$ & $-0.0006 \pm 0.0082$ \\
   &  & $16$ & $0.5031 \pm 0.0564$ & $0.5047 \pm 0.0565$ & $0.2329 \pm 0.0172$ & $+0.0016 \pm 0.0094$ \\
  \cmidrule(l){2-7}
   & $2{,}378$ & $4$ & $0.8587 \pm 0.0272$ & $0.8588 \pm 0.0265$ & $0.8563 \pm 0.0264$ & $+0.0000 \pm 0.0026$ \\
   &  & $8$ & $0.8023 \pm 0.0259$ & $0.8037 \pm 0.0260$ & $0.7912 \pm 0.0265$ & $+0.0013 \pm 0.0040$ \\
   &  & $16$ & $0.7248 \pm 0.0221$ & $0.7250 \pm 0.0218$ & $0.6832 \pm 0.0264$ & $+0.0002 \pm 0.0047$ \\
  \cmidrule(l){2-7}
   & $10{,}000$ & $4$ & $0.8623 \pm 0.0254$ & $0.8622 \pm 0.0254$ & $0.8620 \pm 0.0252$ & $-0.0000 \pm 0.0004$ \\
   &  & $8$ & $0.8120 \pm 0.0216$ & $0.8121 \pm 0.0220$ & $0.8093 \pm 0.0216$ & $+0.0002 \pm 0.0019$ \\
   &  & $16$ & $0.7518 \pm 0.0185$ & $0.7523 \pm 0.0188$ & $0.7443 \pm 0.0185$ & $+0.0006 \pm 0.0022$ \\
\midrule
  $1{,}000$ & $565$ & $4$ & $0.9941 \pm 0.0041$ & $0.9943 \pm 0.0049$ & $0.9762 \pm 0.0093$ & $+0.0002 \pm 0.0060$ \\
   &  & $8$ & $0.9851 \pm 0.0042$ & $0.9878 \pm 0.0035$ & $0.9655 \pm 0.0052$ & $+0.0027 \pm 0.0050$ \\
   &  & $16$ & $0.9854 \pm 0.0020$ & $0.9870 \pm 0.0019$ & $0.4995 \pm 0.0854$ & $+0.0015 \pm 0.0026$ \\
  \cmidrule(l){2-7}
   & $2{,}378$ & $4$ & $0.9919 \pm 0.0064$ & $0.9979 \pm 0.0029$ & $0.9740 \pm 0.0085$ & $+0.0060 \pm 0.0069$ \\
   &  & $8$ & $0.9808 \pm 0.0048$ & $0.9942 \pm 0.0025$ & $0.9657 \pm 0.0040$ & $+0.0134 \pm 0.0053$ \\
   &  & $16$ & $0.9834 \pm 0.0021$ & $0.9917 \pm 0.0019$ & $0.9707 \pm 0.0025$ & $+0.0083 \pm 0.0026$ \\
  \cmidrule(l){2-7}
   & $10{,}000$ & $4$ & $0.9936 \pm 0.0051$ & $0.9992 \pm 0.0021$ & $0.9762 \pm 0.0087$ & $+0.0056 \pm 0.0053$ \\
   &  & $8$ & $0.9728 \pm 0.0047$ & $0.9969 \pm 0.0017$ & $0.9674 \pm 0.0036$ & $+0.0241 \pm 0.0051$ \\
   &  & $16$ & $0.9759 \pm 0.0021$ & $0.9946 \pm 0.0016$ & $0.9717 \pm 0.0024$ & $+0.0187 \pm 0.0028$ \\
\midrule
  $10{,}000$ & $565$ & $4$ & $0.9849 \pm 0.0075$ & $0.9909 \pm 0.0057$ & $0.9760 \pm 0.0115$ & $+0.0061 \pm 0.0096$ \\
   &  & $8$ & $0.9704 \pm 0.0049$ & $0.9795 \pm 0.0045$ & $0.9284 \pm 0.0219$ & $+0.0091 \pm 0.0066$ \\
   &  & $16$ & $0.9750 \pm 0.0024$ & $0.9799 \pm 0.0023$ & $0.0829 \pm 0.0020$ & $+0.0049 \pm 0.0028$ \\
  \cmidrule(l){2-7}
   & $2{,}378$ & $4$ & $0.9783 \pm 0.0080$ & $0.9927 \pm 0.0049$ & $0.9656 \pm 0.0080$ & $+0.0144 \pm 0.0093$ \\
   &  & $8$ & $0.9617 \pm 0.0048$ & $0.9792 \pm 0.0043$ & $0.9618 \pm 0.0042$ & $+0.0176 \pm 0.0063$ \\
   &  & $16$ & $0.9654 \pm 0.0026$ & $0.9783 \pm 0.0023$ & $0.9684 \pm 0.0026$ & $+0.0129 \pm 0.0032$ \\
  \cmidrule(l){2-7}
   & $10{,}000$ & $4$ & $0.9717 \pm 0.0099$ & $0.9930 \pm 0.0056$ & $0.9577 \pm 0.0081$ & $+0.0212 \pm 0.0113$ \\
   &  & $8$ & $0.9571 \pm 0.0052$ & $0.9812 \pm 0.0046$ & $0.9595 \pm 0.0043$ & $+0.0241 \pm 0.0061$ \\
   &  & $16$ & $0.9607 \pm 0.0025$ & $0.9789 \pm 0.0019$ & $0.9632 \pm 0.0023$ & $+0.0181 \pm 0.0032$ \\
\bottomrule
\end{tabular}
\end{table}

\end{document}